\documentclass[11pt,a4paper]{article}
\usepackage[margin=1in]{geometry}
\usepackage[T1]{fontenc}
\usepackage[utf8]{inputenc}
\usepackage{graphicx}
\usepackage{natbib}
\usepackage{amsmath,amssymb,amsfonts,amsthm}
\usepackage{multirow,booktabs,array}
\usepackage[table]{xcolor}
\usepackage{adjustbox}
\usepackage{algorithm,algpseudocode}
\usepackage{enumitem}
\usepackage{caption}
\usepackage{float}
\usepackage{url}
\usepackage{hyperref}
\hypersetup{hidelinks,hypertexnames=false}
\providecommand{\burl}[1]{\url{#1}}
\title{HeteroMix: Dominance-Aware Time-Frequency Fusion for Heterogeneous Multivariate Time Series Forecasting}
\author{Furong Peng$^{1}$, Zhaotong Meng$^{1}$, Enshuang Wang$^{1}$, and Xuan Lu$^{2,*}$\\[0.5em]
\small $^{1}$Institute of Big Data Science and Industry, Shanxi University\\
92 Wucheng Road, Taiyuan 030006, China\\
$^{2}$School of Physics and Electronic Engineering, Shanxi University\\
92 Wucheng Road, Taiyuan 030006, China\\
$^{*}$Corresponding author: \texttt{xuanlu@sxu.edu.cn}\\
Emails: \texttt{pengfr@sxu.edu.cn}\\
\texttt{mengzhaotong@sxu.edu.cn}; \texttt{EnsWangSD@163.com}}
\date{}
\begin{document}
\maketitle
\begin{abstract}
In multivariate forecasting, channels may follow different patterns, and the balance between trend and periodic behavior may change over time within a channel. HeteroMix addresses this variation through parallel temporal and spectral forecasts without imposing a fixed additive decomposition. Both branches process channels independently with shared parameters. A gate derived from autocorrelation, spectral peak concentration, and entropy assigns a mixing weight to each channel and input window. A structural consistency loss penalizes errors in cross-period changes and forecast-horizon shape. We evaluate the model on seven long-horizon datasets, four traffic datasets, and controlled synthetic series. HeteroMix has the lowest reported average mean squared error (MSE) and mean absolute error (MAE) on four of the seven long-horizon datasets. At prediction horizon 96, it also has the lowest reported MSE and MAE on all four traffic datasets, although rankings vary at shorter horizons. In the locked synthetic experiment, the temporal branch has lower test MSE than the spectral branch in trend-dominant, periodic-dominant, and mixed windows. Adaptive fusion does not outperform the best validation-fitted fixed weight.
\end{abstract}

\section{Introduction}

\begin{figure}[htbp]
	\centering
	\includegraphics[width=0.68\linewidth]{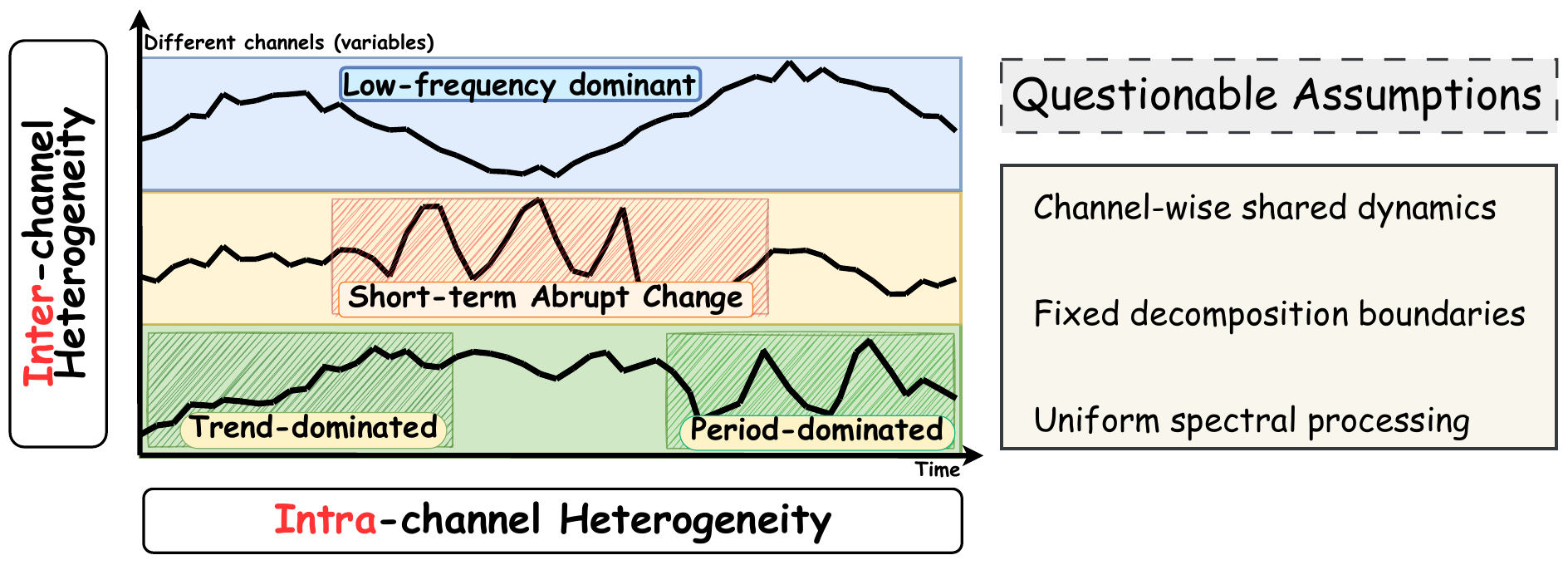}
	\caption{\textbf{Structural heterogeneity in multivariate time series.}
		Channels may exhibit distinct dominant behaviors (inter-channel), and an individual channel may switch between trend-like and periodic-like regimes over time (intra-channel).
		Such patterns challenge common assumptions, including shared cross-channel dynamics, fixed trend--periodicity decomposition, and uniform spectral processing}
	\label{fig:introduction}
\end{figure}

Multivariate forecasting is used in finance~\citep{jibao2025cats}, traffic~\citep{attioui2025traffic}, and energy~\citep{zhou2021informer}. The variables in these datasets need not behave alike, and the same variable may change from one time window to the next. Recent methods address aspects of this variation: PMLF models seasonal and trend components separately~\citep{chen2025pmlf}; TimeMosaic adjusts encoding and decoding to the input and forecast horizon~\citep{2026TimeMosaic}; and PHAT models periods that vary across variables and over time~\citep{ma2026phat}. Here we consider these changes together as \emph{structural heterogeneity}~\citep{kong2025deep,exploringmts}: channels may follow different generating mechanisms (\emph{inter-channel mechanism mismatch}), while the dominant behavior of a channel may change across windows (\emph{intra-channel dominance switching}; Fig.~\ref{fig:introduction}).

A common way to model trend and periodic behavior is to decompose the input before forecasting. DLinear~\citep{dliner}, Autoformer~\citep{autoformer2021}, FEDformer~\citep{fedformer2022}, TFDNet~\citep{tfdnet}, TimesNet~\citep{TimesNet}, and PDF~\citep{PDF} use forms of this approach. The resulting components are useful when they can be separated meaningfully; a fixed decomposition may be less suitable when trend and periodic behavior overlap or change in relative strength across channels and windows.

FreTS~\citep{frets2023}, TimeMixer~\citep{TimeMixer}, and TimeKAN~\citep{timekan} instead use spectral representations to model periodic structure. Distribution correction and adaptive normalization address other forms of non-stationarity~\citep{liu2022nonstationary,liu2023adaptive,ye2024fan}. These choices leave open how strongly a forecast should rely on spectral information when periodicity varies by channel and window. Cross-channel interactions pose a related difficulty: when channels follow different mechanisms, sharing their features may introduce \emph{negative transfer}~\citep{kong2025deep,exploringmts}.

These observations motivate \textbf{HeteroMix}. It models temporal and spectral information in parallel, varies their contributions by channel and input window, and does not require a fixed additive decomposition.

The model has a \emph{Hierarchical Temporal Patch} module for local patterns at multiple scales, a \emph{Heterogeneous Frequency--Phase} module for spectral patterns, and a periodicity-guided gate. Both branches process channels independently with shared parameters. PeriodicityNet uses the input window to assign a mixing weight to each channel. Apart from FFT/IFFT operations, the branches use linear projections and MLP-style predictors.

The main contributions of this study are threefold:
\begin{itemize}
	\item We describe structural heterogeneity through two linked effects: channel mechanisms can differ, and the dominant temporal behavior within a channel can change over time.
	\item We introduce HeteroMix, which combines temporal and spectral forecasts with a channel-wise periodicity gate and does not require a fixed additive decomposition.
	\item We evaluate the model on long-horizon benchmarks, traffic datasets, and synthetic series with controlled heterogeneity. Real-world rankings vary by dataset; the controlled synthetic analysis does not show a spectral-branch advantage in periodic-dominant windows or a gain from adaptive over fixed fusion.
\end{itemize}

\section{Related Work}

\subsection{Decomposition and Structure-based Long-horizon Forecasting}
Trend--periodicity decomposition is common in long-horizon forecasting. DLinear~\citep{dliner}, Autoformer~\citep{autoformer2021}, FEDformer~\citep{fedformer2022}, and TFDNet~\citep{tfdnet} model separated components, while SCINet~\citep{SCINet}, TimesNet~\citep{TimesNet}, and PDF~\citep{PDF} use multi-scale or period-aware designs. When trend and periodic behavior overlap or change in relative strength, a fixed decomposition may miss part of that variation. HeteroMix uses parallel temporal and spectral forecasts and learns how to combine them.

\subsection{Frequency-Domain Modeling and Periodicity-Aware Forecasting}
FreTS~\citep{frets2023} uses an MLP in the frequency domain; TimeMixer~\citep{TimeMixer} and TimeKAN~\citep{timekan} add frequency-aware or band-wise processing; CycleNet~\citep{cyclenet} uses periodic structure for long-horizon forecasting. HeteroMix follows this interest in spectral information but varies its contribution to the final forecast across channels and input windows.

\subsection{Non-Stationarity and Multivariate Modeling}
Non-stationary Transformers~\citep{liu2022nonstationary}, SAN~\citep{liu2023adaptive}, and FAN~\citep{ye2024fan} address changing data distributions through correction or adaptive normalization. Koopa~\citep{liu2023koopa} and U-Mixer~\citep{ma2024u_aaai} model time-varying mechanisms, while SparseTSF~\citep{lin2024sparsetsf} uses a compact inductive bias. Our focus is narrower: the balance between trend-dominant and periodic-dominant behavior within and across channels.

There is also a choice in how to handle channels. PatchTST~\citep{patchtst2023} processes them independently, whereas iTransformer~\citep{itransformer} treats variables as tokens and models their dependencies. Cross-channel information can help, though sharing it may cause negative transfer when the channels behave differently. HeteroMix encodes channels independently and adjusts the mixture of temporal and spectral forecasts for each channel and window.

\subsection{Qualitative Comparison with Time--Frequency and Period-Aware Methods}

Table~\ref{tab:qualitative_comparison} compares HeteroMix with FEDformer~\citep{fedformer2022}, TFDNet~\citep{tfdnet}, TimeMixer~\citep{TimeMixer}, TimesNet~\citep{TimesNet}, and CycleNet~\citep{cyclenet}. It records whether each capability is part of the method's core design.

\begin{table}[t]
	\centering
	
	\caption{Qualitative comparison between HeteroMix and representative time--frequency or period-aware forecasting methods. 
	The comparison focuses on whether each capability is explicitly supported as part of the core model design.}
	\label{tab:qualitative_comparison}
	\begin{adjustbox}{width=\textwidth}

		\begin{tabular}{lccccc}
			\toprule
			\textbf{Method} 
			& \textbf{Explicit trend--period} 
			& \textbf{Frequency/period-domain} 
			& \textbf{Channel-wise} 
			& \textbf{Window-wise dominance} 
			& \textbf{Phase-aware spectral} \\
			& \textbf{decomposition} 
			& \textbf{modeling} 
			& \textbf{adaptation} 
			& \textbf{switching} 
			& \textbf{modeling} \\
			\midrule
			FEDformer  
			& $\checkmark$ 
			& $\checkmark$ 
			& limited 
			& $\times$ 
			& partial \\
			
			TFDNet    
			& $\checkmark$ 
			& $\checkmark$ 
			& limited 
			& $\times$ 
			& partial \\
			
			TimeMixer
			& $\checkmark$ / multi-scale 
			& partial 
			& limited 
			& $\times$ 
			& $\times$ \\
			
			TimesNet 
			& implicit period modeling 
			& $\checkmark$ 
			& limited 
			& $\times$ 
			& $\times$ \\
			
			CycleNet 
			& $\times$ 
			& periodic inductive bias 
			& limited 
			& $\times$ 
			& $\times$ \\
			
			\textbf{HeteroMix} 
			& $\times$ 
			& $\checkmark$ 
			& $\checkmark$ 
			& $\checkmark$ 
			& $\checkmark$ \\
			\bottomrule
		\end{tabular}
\end{adjustbox}
	
	\vspace{0.5mm} \begin{minipage}{\linewidth} \scriptsize \raggedright \textit{Note.} $\checkmark$ indicates that the capability is explicitly supported as part of the core model design; $\times$ indicates that no explicit mechanism is included for the corresponding capability; ``limited'' indicates that the capability is only indirectly supported or is not the primary modeling objective; ``partial'' indicates that related mechanisms are included, but they are not explicitly formulated for structural heterogeneity. \end{minipage}
\end{table}

Table~\ref{tab:qualitative_comparison} places these design choices side by side. FEDformer and TFDNet use explicit trend--period decomposition, TimeMixer mixes information across scales, and TimesNet and CycleNet build on periodic structure. HeteroMix uses separate temporal and complex-spectral forecasts, then adjusts their mixture for each channel and window. Its consistency loss targets errors in cross-period evolution and forecast-horizon shape.

\section{Methodology}
HeteroMix addresses two forms of structural heterogeneity: channel mechanisms may differ, and temporal dominance may change within a channel. It avoids an explicit additive trend--periodicity decomposition and combines a temporal module (\textbf{HTPModule}), a spectral module (\textbf{HFPModule}), a periodicity-guided gating network (\textbf{PeriodicityNet}), and a time--frequency structural consistency regularizer.

\begin{figure}[htbp]
	\centering
	\includegraphics[width=\linewidth]{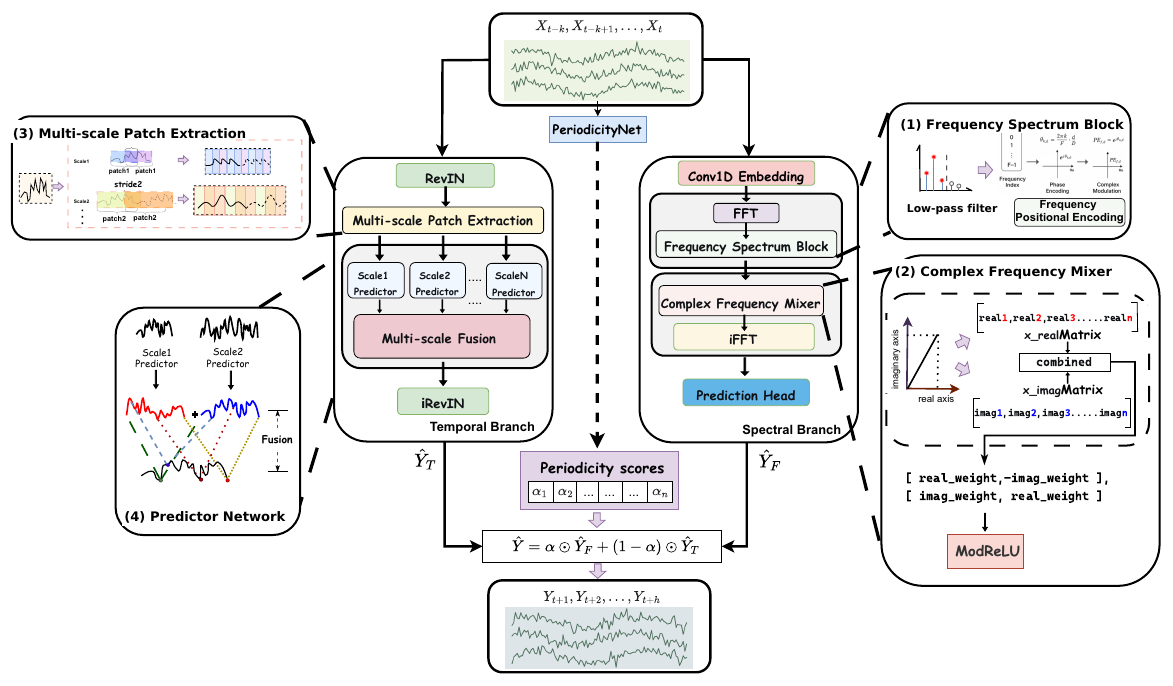}
	\caption{HeteroMix architecture. HTPModule (Hierarchical Temporal Patch Module) extracts and fuses temporal patches at multiple scales. HFPModule (Heterogeneous Frequency--Phase Module) processes complex Fourier features. RevIN/iRevIN denote reversible instance normalization and its inverse; FFT/IFFT denote the forward and inverse fast Fourier transforms. PeriodicityNet combines autocorrelation, peak-power, and spectral-entropy cues into the channel-wise gate $\pi$, which weights the spectral forecast}
	\label{fig:overall_framework}
\end{figure}

Given $X \in \mathbb{R}^{B \times L \times C}$, the temporal and spectral views produce forecasts $\hat{Y}_{\mathrm{T}}, \hat{Y}_{\mathrm{F}} \in \mathbb{R}^{B \times H \times C}$ for horizon $H$. Both views share their encoder parameters across channels, following channel-independent forecasting designs~\citep{patchtst2023}. PeriodicityNet estimates a channel-wise score $\pi \in [0,1]^{B \times C}$ for each input window; this score weights the spectral forecast.
After $\pi$ is broadcast along the horizon, the final prediction is obtained by element-wise mixing:
\begin{equation}
	\hat{Y} = \pi \odot \hat{Y}_{\mathrm{F}} + (1-\pi) \odot \hat{Y}_{\mathrm{T}}.
	\label{eq:fusion}
\end{equation}
The structural regularizer complements the pointwise forecasting loss by penalizing errors in cross-period evolution and forecast-horizon shape. The sections below describe the two views, the gate, and the regularization terms.

\subsection{Temporal View (HTPModule)}

HTPModule (Fig.~\ref{fig:overall_framework}) models local continuity and slower changes at several temporal resolutions. It produces a forecast at each scale and fuses them. The predictors share parameters across channels but process each channel separately, without cross-channel feature mixing.

To account for instance-wise scale shifts, HTPModule first normalizes the input:
\vspace{-1.5em}
\begin{equation}
	\tilde{X} = \text{RevIN}(X), \quad X \in \mathbb{R}^{B \times L \times C}.
\end{equation}

Given the normalized window, it then extracts local segments at $M$ temporal resolutions to capture both short-range fluctuations and slower variations.
Specifically, for each scale with patch length $P_i$ and stride $S_i$, overlapping patches are obtained by \texttt{Unfold}:
\begin{equation}
	\mathcal{P}_i = \text{Unfold}(P_i,S_i)(\tilde{X}), \quad i=1,\ldots,M,
\end{equation}
where $\mathcal{P}_i \in \mathbb{R}^{B \times C \times N_i \times P_i}$ and
\begin{equation}
	N_i = \left\lfloor \frac{L - P_i}{S_i} \right\rfloor + 1.
\end{equation}
Overlapping patches retain nearby observations without aggressive downsampling.

Each scale subsequently converts its patch features into a horizon-wise forecast.
We flatten the patch features into $p_i \in \mathbb{R}^{B \times C \times D_i}$ with $D_i=N_iP_i$, reshape them into $p'_i \in \mathbb{R}^{(BC)\times D_i}$, and apply a shared two-layer predictor:
\begin{equation}
	\hat{y}_i = \sigma(p'_i W_{i1} + b_{i1}) W_{i2} + b_{i2}, \quad \hat{y}_i \in \mathbb{R}^{(BC)\times H}.
\end{equation}
Reshaping back yields $\hat{Y}_i \in \mathbb{R}^{B \times H \times C}$.

Finally, the scale-specific forecasts are fused to form the temporal view prediction:
\begin{equation}
	\hat{Y}_{\mathrm{T}} = \phi\!\left([\hat{Y}_1;\hat{Y}_2;\ldots;\hat{Y}_M] W_f + b_f\right),
\end{equation}
and inverse normalization (iRevIN) is applied to restore the original scale:
\begin{equation}
	\hat{Y}_{\mathrm{T}} \leftarrow \text{iRevIN}(\hat{Y}_{\mathrm{T}}).
\end{equation}
HTPModule supplies a temporal forecast that PeriodicityNet combines with the spectral forecast.

\subsection{Spectral View (HFPModule)}

HFPModule (Fig.~\ref{fig:overall_framework}) models periodic structure in the frequency domain~\citep{fedformer2022,frets2023,TimeMixer,timekan}. Because periodic patterns can change in amplitude, phase, and spectral content, it processes the signal in the complex spectrum and mixes frequency--phase features.

Given $X \in \mathbb{R}^{B \times L \times C}$, HFPModule first uses a shared temporal embedding to map each channel to $D$-dimensional features:
\begin{equation}
	H_t = \text{Conv1D}(X), \quad H_t \in \mathbb{R}^{B \times C \times L \times D},
\end{equation}
A standard sinusoidal positional encoding is then added to obtain $\widetilde{H}_t$.

To reveal periodic structures, FFT is subsequently applied along the temporal length dimension:
\begin{equation}
	H_f = \mathcal{F}\{\widetilde{H}_t\}=\text{FFT}(\widetilde{H}_t), \quad H_f \in \mathbb{C}^{B \times C \times F \times D},
\end{equation}
where $F$ denotes the number of frequency bins (typically $F=L$).
High-frequency perturbations are suppressed using a low-pass mask $M\in\{0,1\}^{F}$, which retains the lowest $k$ frequency bins and zeros out the remaining bins:
\begin{equation}
	k=\lfloor r_c\cdot F\rfloor, \quad \widetilde{H}_f = H_f \odot M,
\end{equation}
which preserves the IFFT length while filtering noise.

Since FFT coefficients do not encode frequency coordinates explicitly, a complex frequency positional encoding is introduced for the retained bins:
\begin{equation}
	\text{PE}_f(u)=\exp\!\left(j\cdot 2\pi \frac{u}{k}\right), \quad u=0,\ldots,k-1,
\end{equation}
and applied to $\widetilde{H}_f$ by broadcasting along the $B$, $C$, and $D$ dimensions.
To model amplitude--phase coupling, a complex linear transformation is used to mix real and imaginary components:
\begin{equation}
	y=(x_r W_r-x_i W_i)+j(x_r W_i+x_i W_r),
\end{equation}
where $W_r$ and $W_i$ are real-valued weight matrices. The complex linear transformation is followed by a lightweight complex mixing stack and a nonlinear activation.

The mixed spectrum is finally mapped back to the time domain using inverse FFT:
\begin{equation}
	\hat{H}_t=\mathcal{F}^{-1}\{\widetilde{H}_f\}=\text{IFFT}(\widetilde{H}_f),
\end{equation}
and a lightweight prediction head produces the spectral view forecast $\hat{Y}_{\mathrm{F}} \in \mathbb{R}^{B \times H \times C}$ from $\hat{H}_t$ (using the real part or an equivalent real-valued projection).

\subsection{Channel-Wise Periodicity Scoring Network (PeriodicityNet)}

Periodic strength can differ across channels and windows. A fixed time--frequency weighting assigns the same mixture in each case, so PeriodicityNet estimates a channel-wise gate $\pi \in [0,1]^{B \times C}$ to combine $\hat{Y}_{\mathrm{T}}$ and $\hat{Y}_{\mathrm{F}}$.

\subsubsection{Efficient Statistics from a Shared FFT}
The input window is reshaped from $X \in \mathbb{R}^{B \times L \times C}$ to $x \in \mathbb{R}^{(BC) \times L}$, enabling FFT-based statistics to be computed independently for each channel using shared operations:
\begin{equation}
	X_f = \mathcal{F}(x), \quad P(u)=|X_f(u)|^2,
\end{equation}
where $P(u)$ denotes the power spectrum and $F$ is the number of frequency bins.

\subsubsection{Three Complementary Periodicity Cues}
PeriodicityNet uses three cues to score periodic salience.
First, an \emph{autocorrelation peak} measures temporal repeatability via the Wiener--Khinchin identity~\citep{vlachos2005periodicity}:
\begin{equation}
	r^{(\text{acf})}=\max_{\tau>0}\frac{|r(\tau)|}{|r(0)|}, \quad r(\tau)=\mathcal{F}^{-1}(P).
\end{equation}
Second, \emph{power concentration} quantifies whether the spectral energy is dominated by a single frequency~\citep{vlachos2005periodicity}:
\begin{equation}
	r^{(\text{pow})}=\frac{\max_u P(u)}{\sum_u P(u)}.
\end{equation}
Third, \emph{spectral structure entropy} captures spectrum sharpness using a normalized entropy score~\citep{kang2017visualising}:
\begin{equation}
	r^{(\text{ent})}=1-\frac{-\sum_u p(u)\log p(u)}{\log F}, \quad p(u)=\frac{P(u)}{\sum_u P(u)}.
\end{equation}

\subsubsection{Gate Prediction}
The three cues are concatenated as $f=[r^{(\text{acf})},r^{(\text{pow})},r^{(\text{ent})}]$ and mapped to a channel-wise gate through a lightweight MLP with temperature scaling:
\begin{equation}
	\pi=\sigma\!\big(\beta \cdot \text{MLP}(f)\big),
\end{equation}
where $\beta>0$ controls the sharpness of the gate and $\sigma(\cdot)$ is the sigmoid function.
After reshaping $\pi$ back to $\mathbb{R}^{B \times C}$, it is applied in Eq.~(\ref{eq:fusion}) to mix the temporal and spectral forecasts.

\subsection{Time--Frequency Structural Consistency Regularization}

MSE supervises each prediction step independently. We add two terms that penalize mismatches in cross-period changes and forecast-horizon shape, without imposing a fixed decomposition.

\subsubsection{Periodic Consistency (Cross-period Evolution)}

When a dominant period exists, forecasts should also preserve how values change from one period to the next.
Let $T$ denote a reference period length.
If a dataset provides a known seasonal period, that value is used; otherwise, $T$ is estimated from the dominant frequencies in the training set, following period-aware modeling strategies~\citep{TimesNet,PDF}.
When $T \ge H$, this term is omitted.
The cross-period differences are defined as
\begin{equation}
	\Delta y_{b,t,c}=y_{b,t+T,c}-y_{b,t,c}, \quad
	\Delta \hat{y}_{b,t,c}=\hat{y}_{b,t+T,c}-\hat{y}_{b,t,c},
\end{equation}
and the periodic-consistency loss penalizes the mismatch between the predicted and ground-truth cross-period differences:
\begin{equation}
	\mathcal{L}_{\text{per}}=
	\frac{1}{BC(H-T)} \sum_{b=1}^{B}\sum_{c=1}^{C}\sum_{t=1}^{H-T}
	(\Delta y_{b,t,c}-\Delta \hat{y}_{b,t,c})^2.
\end{equation}

\subsubsection{Trend Consistency (Long-horizon Shape)}

To preserve trend-like evolution over the forecast horizon, we use a correlation-based regularizer between the predicted and ground-truth sequences of each channel:
\begin{equation}
	\rho_{b,c}=
	\frac{\mathrm{Cov}(y_{b,:,c},\hat{y}_{b,:,c})}
	{\sigma_{y_{b,:,c}}\sigma_{\hat{y}_{b,:,c}}+\epsilon},
\end{equation}
leading to the trend-consistency loss
\begin{equation}
	\mathcal{L}_{\text{tr}}=
	1-\frac{1}{BC}\sum_{b=1}^{B}\sum_{c=1}^{C}\rho_{b,c}.
\end{equation}

\subsubsection{Training Objective}
We train with the pointwise loss and both structural terms:
\begin{equation}
	\mathcal{L}=\mathcal{L}_{\text{mse}}+\lambda_{\text{per}}\mathcal{L}_{\text{per}}+\lambda_{\text{tr}}\mathcal{L}_{\text{tr}},
\end{equation}
where $\lambda_{\text{per}}$ and $\lambda_{\text{tr}}$ control the strengths of the periodic- and trend-consistency regularizers, respectively.
In all experiments, we fix $\lambda_{\text{per}}=0.3$ and $\lambda_{\text{tr}}=0.5$ across datasets without dataset-specific tuning.

\section{Experiments}
\label{sec:experiments}

We evaluate HeteroMix on real-world forecasting benchmarks, synthetic series with controlled heterogeneity, and targeted analyses of its design choices. Unless stated otherwise, we follow the standard long-term time series forecasting (LTSF) protocol.

\subsection{Experimental Setup}

\subsubsection{Datasets}
We consider two experimental settings.
\textbf{(i) Long-horizon benchmarks:} ETTh1, ETTh2, ETTm1, and ETTm2 from ETTDataset~\citep{dataset_ettdataset}, together with Weather, Exchange-Rate, and Solar-AL from the preprocessed long-term forecasting benchmark collection~\citep{dataset_autoformer}; these datasets are widely used in recent LTSF studies~\citep{autoformer2021,fedformer2022,patchtst2023,itransformer}.
\textbf{(ii) Short-horizon traffic benchmarks:} PEMS03, PEMS04, PEMS07, and PEMS08 from the STSGCN data release~\citep{dataset_stsgcn,song2020spatial}, where sensors exhibit pronounced spatial and temporal heterogeneity.

\subsubsection{Forecasting Protocol and Metrics}
For long-horizon evaluation, the input length is fixed at $L=96$. We evaluate prediction horizons $H \in \{96,192,336,720\}$.
For the PEMS datasets, we use the short-horizon forecasting protocol with $H \in \{12,24,48,96\}$.
All datasets are chronologically split into train/validation/test sets. We report mean squared error (MSE) and mean absolute error (MAE).

\subsubsection{Baselines}
We compare representative methods from four paradigms:
\textbf{decomposition-based} DLinear~\citep{dliner}, FEDformer~\citep{fedformer2022}, and TFDNet~\citep{tfdnet};
\textbf{frequency/periodicity-aware} TimesNet~\citep{TimesNet}, FreTS~\citep{frets2023}, and TimeKAN~\citep{timekan};
\textbf{Transformer-based} PatchTST~\citep{patchtst2023}, iTransformer~\citep{itransformer}, TimeXer~\citep{2024timexer}, and TimeMosaic~\citep{2026TimeMosaic};
\textbf{dependency-based} TimeFilter~\citep{hu2025timefilter}.
For PEMS, CycleNet~\citep{cyclenet} is additionally included.
Official implementations are used whenever available.

\subsubsection{Implementation Details}
All models are trained with Adam, and hyperparameters are tuned according to validation performance.
Detailed training configurations and hardware settings are provided in Appendix~\ref{app:experimental_setup}.

\subsection{Long-horizon Forecasting under Structural Heterogeneity}
\begin{table}[t]
	\centering
	
	\caption{\textbf{Overall forecasting performance on heterogeneous multivariate benchmarks (Avg over horizons).}
		We report MSE/MAE averaged over $H \in \{96,192,336,720\}$.
		Full horizon-wise results are provided in Appendix~\ref{app:long_horizon}. Lower is better.}
	\label{tab:results_overall}
	\begin{adjustbox}{width=\linewidth}

	\setlength{\tabcolsep}{1.8pt}
	\begin{tabular}{lcccccccccccccccccccccc}
		\toprule
		\textbf{Dataset} &
		\multicolumn{2}{c}{\textbf{Ours}} &
		\multicolumn{2}{c}{\textbf{TimeMosaic}} &
		\multicolumn{2}{c}{\textbf{TimeFilter}} &
		\multicolumn{2}{c}{\textbf{TimeXer}} &
		\multicolumn{2}{c}{\textbf{TimeKAN}} &
		\multicolumn{2}{c}{\textbf{DLinear}} &
		\multicolumn{2}{c}{\textbf{iTransformer}} &
		\multicolumn{2}{c}{\textbf{PatchTST}} &
		\multicolumn{2}{c}{\textbf{FEDformer}} &
		\multicolumn{2}{c}{\textbf{TimesNet}} &
		\multicolumn{2}{c}{\textbf{TFDNet}} \\
		& MSE & MAE & MSE & MAE & MSE & MAE & MSE & MAE & MSE & MAE & MSE & MAE & MSE & MAE & MSE & MAE & MSE & MAE & MSE & MAE & MSE & MAE \\
		\midrule
		ETTh1         & \textbf{0.537} & \underline{0.524} & 0.661 & 0.586 & 0.620 & 0.574 & 0.686 & 0.606 & 0.929 & 0.697 & 0.641 & 0.575 & \underline{0.543} & 0.525 & 0.550 & \textbf{0.521} & 0.688 & 0.618 & \textbf{0.537} & 0.525  & 1.104 & 0.759 \\
		ETTh2         & \textbf{0.225} & \textbf{0.330} & 0.251 & 0.340 & 0.296 & 0.378 & 0.270 & 0.359 & \underline{0.232} & \underline{0.331} & 0.255 & 0.361 & 0.249 & 0.342 & 0.246 & 0.340 & 0.282 & 0.380 & 0.279 & 0.366 & 0.355 & 0.421 \\
		ETTm1         & \textbf{0.446} & \textbf{0.444} & 0.545 & 0.513 & 0.578 & 0.509 & 0.568 & 0.527 & 0.500 & 0.482 & 0.471 & 0.459 & 0.476 & 0.463 & 0.464 & \underline{0.457} & 0.539 & 0.528 & \underline{0.458} & 0.472 & 0.574 & 0.520 \\
		ETTm2         & \textbf{0.165} & \textbf{0.273} & \underline{0.172} & \underline{0.277} & 0.193 & 0.301 & 0.186 & 0.294 & 0.176 & 0.285 & 0.177 & 0.291 & 0.179 & 0.285 & 0.174 & 0.281 & 0.188 & 0.300 & 0.176 & 0.284 & 0.197 & 0.306 \\
		Weather       & \textbf{0.244} & \underline{0.272} & 0.251 & \textbf{0.267} & \textbf{0.244} & 0.275 & \underline{0.245} & 0.273 & 0.246 & 0.277 & 0.266 & 0.318 & 0.260 & 0.280 & 0.257 & 0.279 & 0.733 & 0.624 & 0.267 & 0.302 & 0.310 & 0.317 \\
		Exchange-Rate & \textbf{0.272} & \textbf{0.377} & 0.348 & \underline{0.397} & 0.553 & 0.481 & 0.404 & 0.424 & 0.411 & 0.443 & \underline{0.314} & 0.417 & 0.366 & 0.407 & 0.373 & 0.412 & 0.504 & 0.503 & 0.416 & 0.443 & 0.431 & 0.459 \\
		Solar-AL      & \underline{0.225} & \underline{0.256} & 0.240 & 0.270 & \textbf{0.223} & \textbf{0.250} & 0.270 & 0.334 & - & - & 0.328 & 0.399 & 0.232 & 0.261 & 0.285 & 0.333 & 0.328 & 0.383 & 0.403 & 0.374 & 0.435 & 0.421 \\
		\bottomrule
	\end{tabular}
\end{adjustbox}
	
	\vspace{0.5mm}
	\begin{minipage}{\linewidth}
		\scriptsize \raggedright \textit{Note.}
		Bold denotes the best result, including ties; underline denotes the second distinct result, including ties; ``-'' denotes unavailable results.
	\end{minipage}
\end{table}

Table~\ref{tab:results_overall} shows a mixed pattern across datasets. HeteroMix has the lowest average MSE and MAE on ETTh2, ETTm1, ETTm2, and Exchange-Rate. It has the lowest MSE but not the lowest MAE on ETTh1; it ties for the lowest MSE on Weather and ranks second on both measures on Solar-AL. These are reported point estimates without across-seed uncertainty or significance tests, so small gaps between methods should be interpreted cautiously.

\subsection{Traffic Forecasting with Strong Inter-Channel Heterogeneity (PEMS)}

The PEMS results in Table~\ref{tab:unified_pems_comparison} also depend on the forecast horizon. HeteroMix has the lowest reported MSE and MAE on all four datasets at horizon 96, while several baselines match or outperform it at shorter horizons. The model-level comparison cannot identify how much each component contributes.

\begin{table}[t]
	\centering
	
	\caption{Forecasting Performance on PEMS Datasets}
	\label{tab:unified_pems_comparison}
	\begin{adjustbox}{width=0.82\linewidth}
	\scriptsize
	\renewcommand{\arraystretch}{0.68}
	\setlength{\tabcolsep}{0.8pt}
	\begin{tabular}{llcccccccccccccc}
		\toprule
		\textbf{Dataset} & \textbf{PL} & \multicolumn{2}{c}{\textbf{Ours}} & \multicolumn{2}{c}{\textbf{TimeXer}} & \multicolumn{2}{c}{\textbf{TimeMosaic}} & \multicolumn{2}{c}{\textbf{iTransformer}} & \multicolumn{2}{c}{\textbf{CycleNet}} & \multicolumn{2}{c}{\textbf{DLinear}} & \multicolumn{2}{c}{\textbf{PatchTST}} \\
		\cmidrule(lr){3-4} \cmidrule(lr){5-6} \cmidrule(lr){7-8} \cmidrule(lr){9-10} \cmidrule(lr){11-12} \cmidrule(lr){13-14} \cmidrule(lr){15-16}
		& & MSE & MAE & MSE & MAE & MSE & MAE & MSE & MAE & MSE & MAE & MSE & MAE & MSE & MAE \\
		\midrule
		\multirow{4}{*}{\textbf{PEMS03}}
		& 12 & \underline{0.085} & \underline{0.194} & 0.131 & 0.278 & 0.110 & 0.236 & \textbf{0.077} & \textbf{0.186} & 0.097 & 0.207 & 0.142 & 0.269 & \underline{0.085} & 0.197 \\
		& 24 & 0.128 & \underline{0.241} & 0.172 & 0.318 & 0.186 & 0.312 & \textbf{0.117} & \textbf{0.230} & 0.174 & 0.281 & 0.218 & 0.338 & \underline{0.125} & \underline{0.241} \\
		& 48 & \underline{0.205} & 0.315 & 0.252 & 0.385 & 0.235 & \textbf{0.298} & \textbf{0.196} & \underline{0.305} & 0.367 & 0.419 & 0.347 & 0.440 & 0.208 & 0.321 \\
		& 96 & \textbf{0.257} & \textbf{0.362} & 0.360 & 0.463 & 0.342 & 0.429 & 0.335 & 0.414 & 0.679 & 0.597 & 0.467 & 0.524 & \underline{0.274} & \underline{0.375} \\
		\midrule
		\multirow{4}{*}{\textbf{PEMS04}}
		& 12 & \textbf{0.095} & \underline{0.209} & 0.150 & 0.302 & 0.131 & 0.265 & \textbf{0.095} & \textbf{0.202} & 0.113 & 0.224 & 0.188 & 0.315 & \underline{0.097} & 0.213 \\
		& 24 & \underline{0.146} & \textbf{0.258} & 0.180 & 0.326 & 0.223 & 0.356 & 0.149 & \underline{0.260} & 0.196 & 0.300 & 0.259 & 0.371 & \textbf{0.142} & \underline{0.260} \\
		& 48 & \textbf{0.219} & \textbf{0.324} & 0.267 & 0.401 & 0.243 & \underline{0.330} & \underline{0.239} & 0.334 & 0.401 & 0.441 & 0.379 & 0.457 & 0.240 & 0.342 \\
		& 96 & \textbf{0.281} & \textbf{0.379} & 0.376 & 0.481 & 0.648 & 0.596 & 0.392 & 0.450 & 0.746 & 0.635 & 0.466 & 0.515 & \underline{0.325} & \underline{0.407} \\
		\midrule
		\multirow{4}{*}{\textbf{PEMS07}}
		& 12 & \textbf{0.071} & \textbf{0.158} & 0.119 & 0.270 & - & - & \underline{0.073} & \underline{0.176} & 0.090 & 0.200 & 0.132 & 0.263 & 0.080 & 0.189 \\
		& 24 & \textbf{0.089} & \textbf{0.176} & 0.142 & 0.288 & - & - & \underline{0.113} & \underline{0.222} & 0.166 & 0.275 & 0.225 & 0.343 & 0.121 & 0.233 \\
		& 48 & \textbf{0.115} & \textbf{0.200} & 0.209 & 0.324 & - & - & \underline{0.190} & \underline{0.295} & 0.347 & 0.408 & 0.408 & 0.466 & 0.249 & 0.346 \\
		& 96 & \textbf{0.265} & \textbf{0.347} & 0.367 & 0.401 & - & - & \underline{0.301} & \underline{0.388} & 0.675 & 0.597 & 0.600 & 0.557 & 0.397 & 0.442 \\
		\midrule
		\multirow{4}{*}{\textbf{PEMS08}}
		& 12 & \textbf{0.090} & \underline{0.191} & 0.157 & 0.304 & 0.127 & 0.261 & 0.191 & \textbf{0.187} & 0.214 & 0.206 & 0.470 & 0.491 & \underline{0.099} & 0.210 \\
		& 24 & \textbf{0.140} & 0.251 & 0.212 & 0.351 & 0.203 & 0.321 & 0.238 & \textbf{0.234} & 0.285 & 0.283 & 0.201 & 0.323 & \underline{0.145} & \underline{0.249} \\
		& 48 & \textbf{0.214} & \textbf{0.311} & 0.319 & 0.428 & 0.384 & 0.450 & 0.332 & 0.345 & 0.424 & 0.383 & 0.288 & 0.386 & \underline{0.236} & \underline{0.333} \\
		& 96 & \textbf{0.293} & \textbf{0.357} & 0.481 & 0.508 & 0.629 & 0.552 & 0.476 & 0.484 & 0.633 & 0.527 & 0.694 & 0.576 & \underline{0.312} & \underline{0.384} \\
		\bottomrule
	\end{tabular}
\end{adjustbox}
	
	\vspace{0.5mm}
	\begin{minipage}{0.82\linewidth}
		\scriptsize \raggedright \textit{Note.}
		PL denotes prediction length. Bold denotes the best result, including ties; underline denotes the second distinct result, including ties; ``-'' denotes unavailable results.
	\end{minipage}
\end{table}

\subsection{State-Dependent Branch Complementarity and Fusion}
\label{subsec:synthetic_heterogeneity}

We generated eight-channel, 20{,}000-step series at three heterogeneity levels using $x_c(t)=a_c(t)T_c(t)+b_c(t)P_c(t)+\epsilon_c(t)$. The trend combines smooth local variation and slope changes; the periodic signal combines three sinusoids selected from periods 24, 32, 48, and 96. None is a fixed mixed state, whereas Weak and Strong alternate among trend-dominant, periodic-dominant, and mixed states with smoothed boundaries. Channel-specific state proportions, generator settings, and the purged 70/10/20 temporal split are documented in Appendix~\ref{sec:synthetic_state_complementarity}. Three final seeds (2025--2027) were evaluated after locking the configuration using validation-only development data.

\begin{figure}[t]
	\centering
	\includegraphics[width=\textwidth]{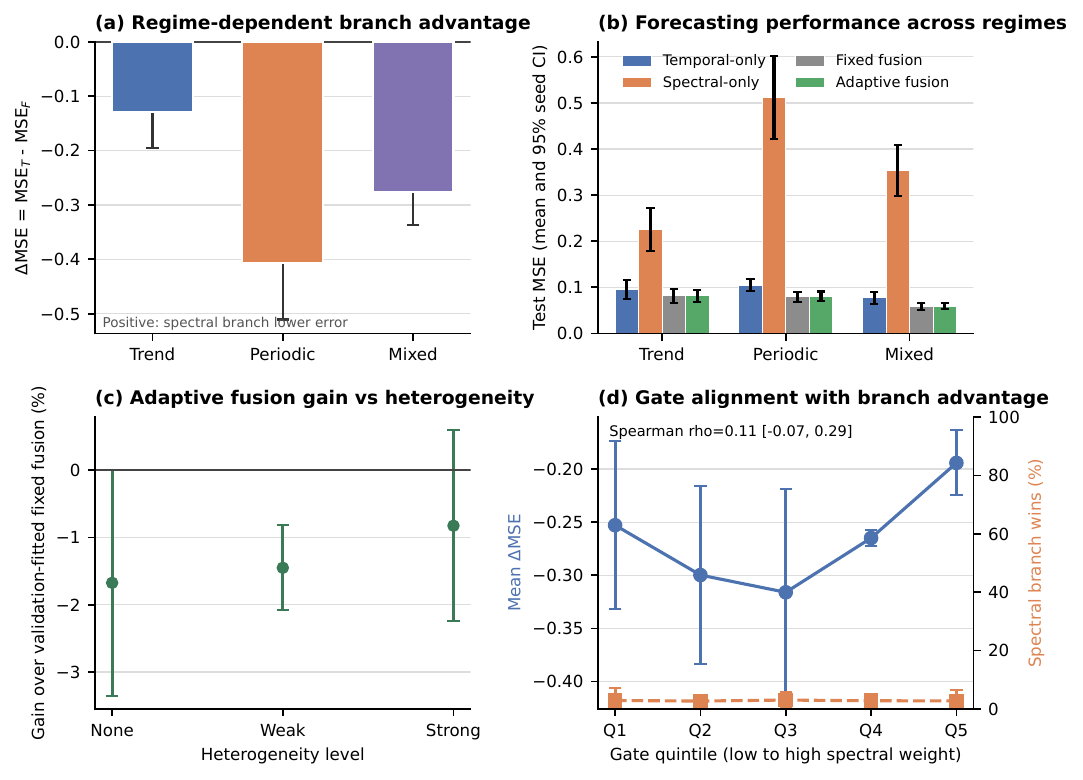}
	\caption{\textbf{Controlled test of state-dependent branch complementarity and adaptive fusion.} (a) Branch advantage $\Delta e=\mathrm{MSE}_T-\mathrm{MSE}_F$ by generated state; positive values favor the spectral branch. (b) Test MSE for temporal-only, spectral-only, validation-fitted fixed fusion, and adaptive fusion. (c) Adaptive-fusion gain over fixed fusion as heterogeneity increases; positive values favor adaptive fusion. (d) Mean branch advantage and spectral-branch win fraction across gate-weight quintiles. State and gate panels pool Weak and Strong conditions. Error bars are 95\% Student-$t$ intervals across three independent seeds.}
	\label{fig:synthetic_complementarity}
\end{figure}

Figure~\ref{fig:synthetic_complementarity} summarizes test results. In panel (a), $\Delta e=\mathrm{MSE}_T-\mathrm{MSE}_F$ is negative in every state: $-0.1299$ (95\% CI $[-0.1952,-0.0645]$) for trend-dominant, $-0.4070$ ($[-0.5108,-0.3032]$) for periodic-dominant, and $-0.2765$ ($[-0.3366,-0.2163]$) for mixed windows. Thus, this locked experiment shows no branch-advantage reversal; the temporal branch also has lower error in periodic-dominant windows.

Panel (b) compares both branches with fixed and adaptive fusion. Averaged over the three conditions, adaptive fusion has 1.32\% higher MSE than the validation-fitted fixed weight (95\% CI for gain: $[-2.30,-0.33]\%$; positive gain favors adaptive fusion). Gains are negative at None ($-1.67\%$), Weak ($-1.45\%$), and Strong ($-0.83\%$). Panel (c) does not establish increasing adaptive-fusion benefit with heterogeneity: Strong minus None gain is $0.85$ percentage points (95\% CI $[-0.002,1.699]$). Panel (d) shows a weak gate--advantage association (Spearman $\rho=0.111$, 95\% CI $[-0.072,0.295]$); the same-channel shuffled-gate control is inconclusive (shuffled minus adaptive MSE $0.00016$, 95\% CI $[-0.00008,0.00040]$). Intervals use three independent seed-level estimates, not overlapping windows.

\subsection{Channel-Wise Gate Adaptation}
\label{sec:gate_behavior}

\begin{figure}[htbp]
	\centering
	\includegraphics[width=0.7\linewidth]{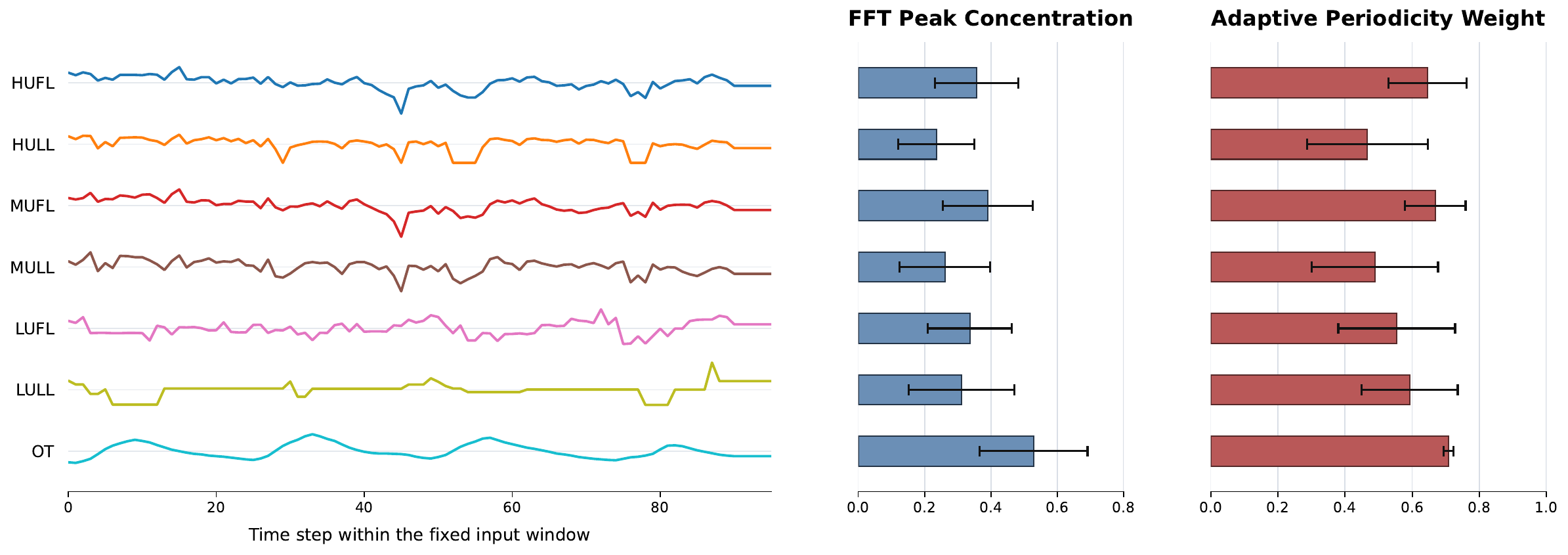}
	\caption{\textbf{Channel-wise periodicity analysis on ETTh2 with input length $L=96$.}
		The left panel shows channel waveforms; the middle panel shows fast Fourier transform (FFT) peak concentration (the share of spectral power in the strongest frequency); the right panel shows $\pi$, the learned weight on the spectral forecast. Bars are test-window means and error bars are standard deviations}
	\label{fig:channel_effect}
\end{figure}

Figure~\ref{fig:channel_effect} compares waveforms, FFT peak concentration, and learned spectral weights across the seven ETTh2 channels at input length $L=96$. OT has a smooth recurring waveform and the highest mean value on both plotted measures, whereas HULL and MULL receive lower mean weights. The weight ordering does not exactly follow peak concentration, consistent with PeriodicityNet's use of autocorrelation strength and spectral entropy as additional inputs.

\subsection{Local-Regime Gate Adaptation}
\label{sec:local_gate_behavior}

To examine changes within a channel, we slide a window of length $L=96$ across the ETTh1 OT series with stride 8 and plot the gate at each window center. Because $\pi$ weights the spectral branch, values above 0.5 place more weight on its forecast.

\begin{figure}[htbp]
	\centering
	\includegraphics[width=0.7\linewidth]{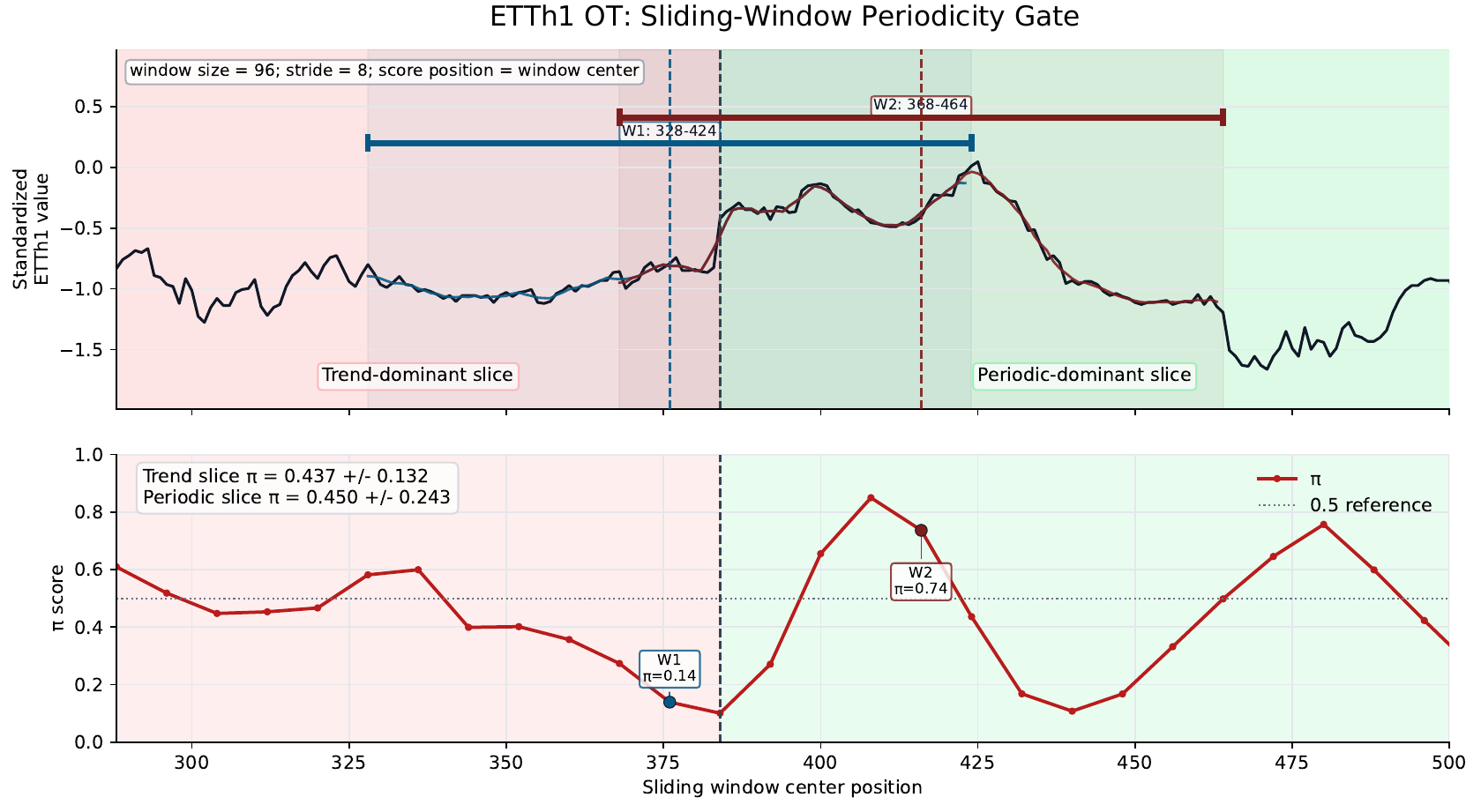}
	\caption{\textbf{Sliding-window gate on the OT (oil temperature) channel of ETTh1.}
		The upper panel shows the standardized signal and two input windows; the lower panel shows $\pi$, the weight on the spectral forecast. With window length 96 and stride 8, the gate changes from 0.14 in W1 to 0.74 in W2 as the signal shifts from trend-dominant to periodic-dominant behavior}
	\label{fig:sliding_gate_behavior}
\end{figure}

In Fig.~\ref{fig:sliding_gate_behavior}, the gate stays at or below about 0.5 through the smoother region, then rises after position 384 as recurring fluctuations become more pronounced. It exceeds 0.8 in part of the later region.

The highlighted windows overlap substantially yet receive different weights: $\pi=0.14$ for W1 (positions 328--424) and $\pi=0.74$ for W2 (positions 368--464). The learned gate thus varies across windows of the same channel, although this plot alone cannot show which input cue drives the change.

\subsection{Comparison with Fixed Fusion Weights}
\label{sec:gating_optimality}

\begin{figure}[htbp]
\centering
\begin{minipage}[t]{0.49\linewidth}
\centering
\includegraphics[width=\linewidth]{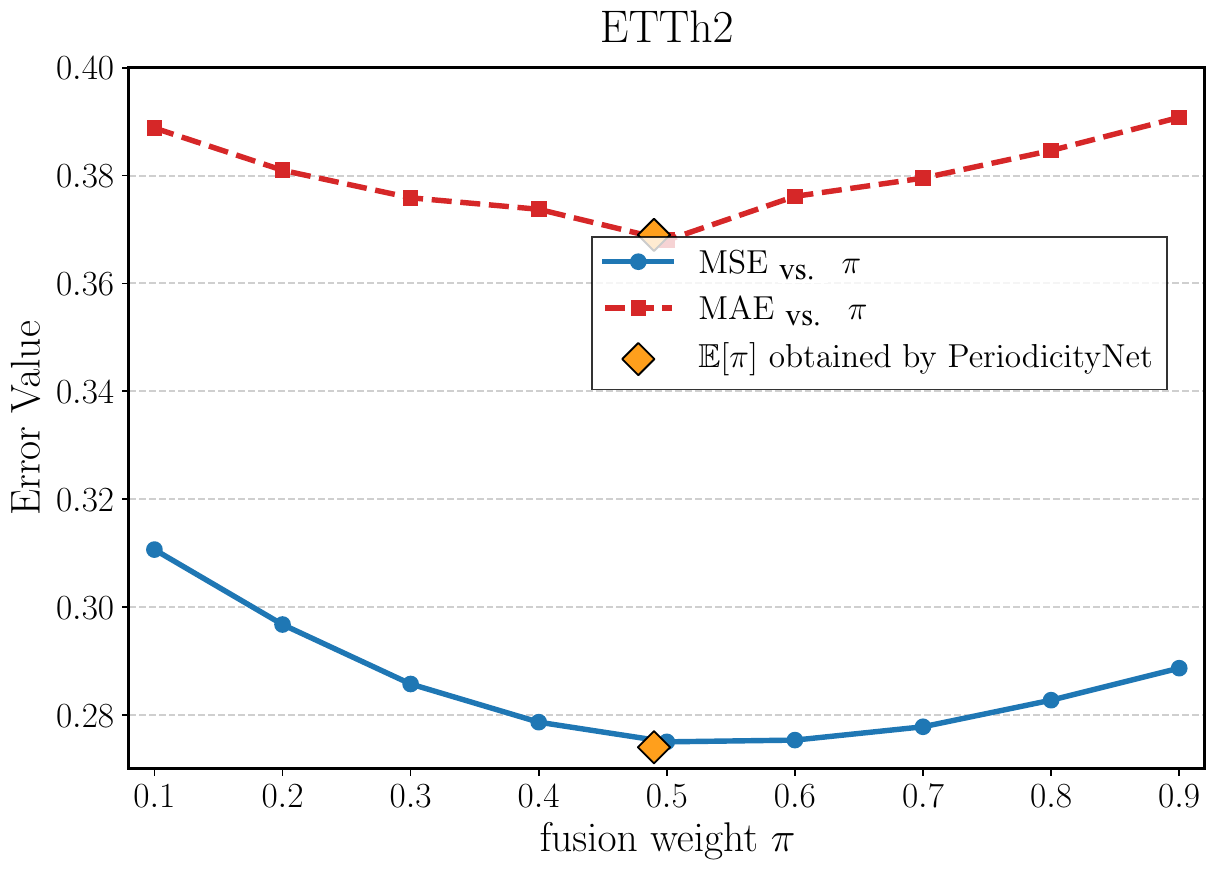}
\par\small (a)
\end{minipage}\hfill
\begin{minipage}[t]{0.49\linewidth}
\centering
\includegraphics[width=\linewidth]{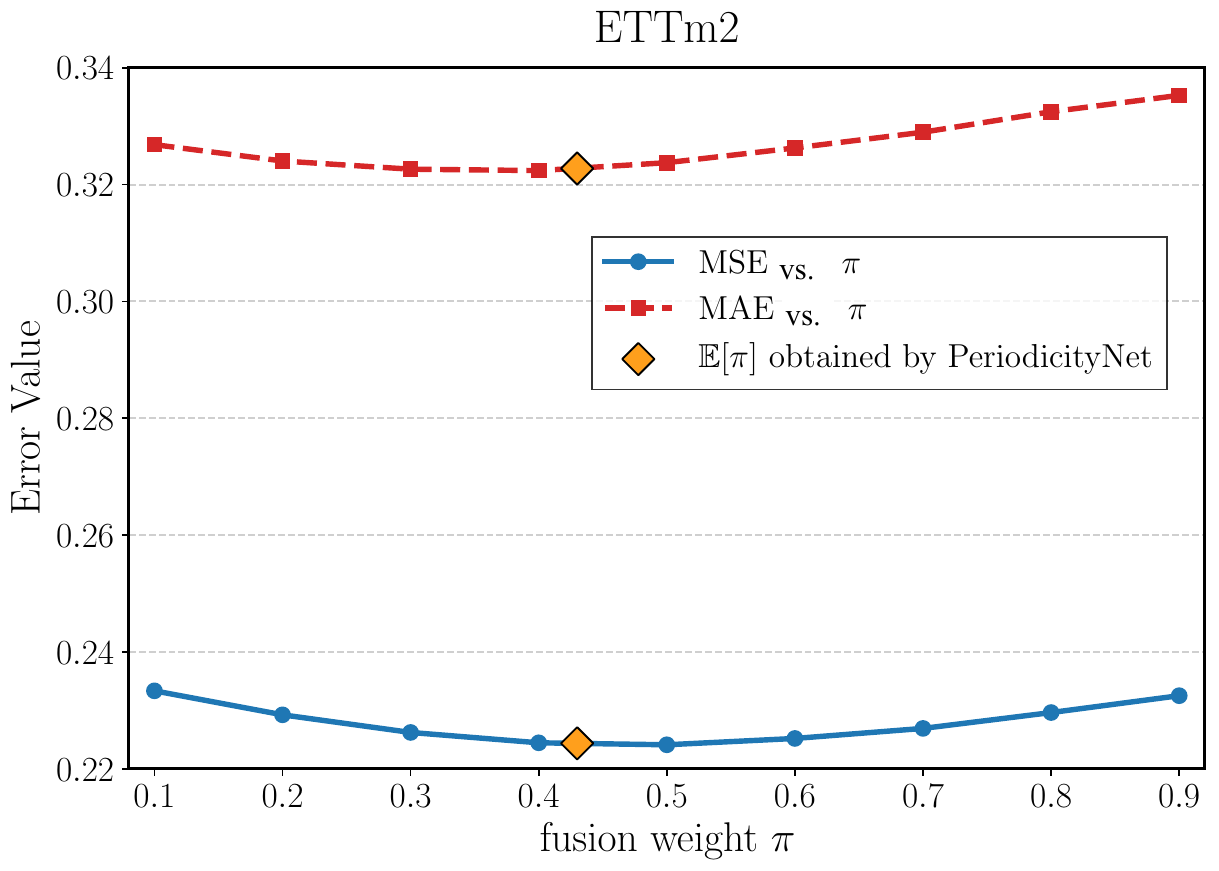}
\par\small (b)
\end{minipage}
\caption{Fixed fusion-weight sensitivity: (a) ETTh2 and (b) ETTm2. Each plot shows mean squared error (MSE) and mean absolute error (MAE) against the fixed spectral weight $\bar{\pi}$. Orange diamonds mark the mean gate value $\mathbb{E}[\pi]$ learned by PeriodicityNet across channels and input windows; lower error is better}
\label{fig:fusion_sensitivity}
\end{figure}

As a reference, we replace $\pi\in[0,1]^{B\times C}$ with a single weight $\bar{\pi}\in[0,1]$ shared across channels and windows. We sweep $\bar{\pi}$ on the same validation split to find the best fixed value $\bar{\pi}^{*}$. Figure~\ref{fig:fusion_sensitivity} compares this sweep with the mean learned gate on ETTh2 and ETTm2. The comparison concerns the mean weight; it does not assess whether the gate chosen for any individual window is optimal.

\subsection{Dual-Branch Reconstruction Visualization}

\begin{figure}[htbp]
\centering
\includegraphics[width=0.9\linewidth]{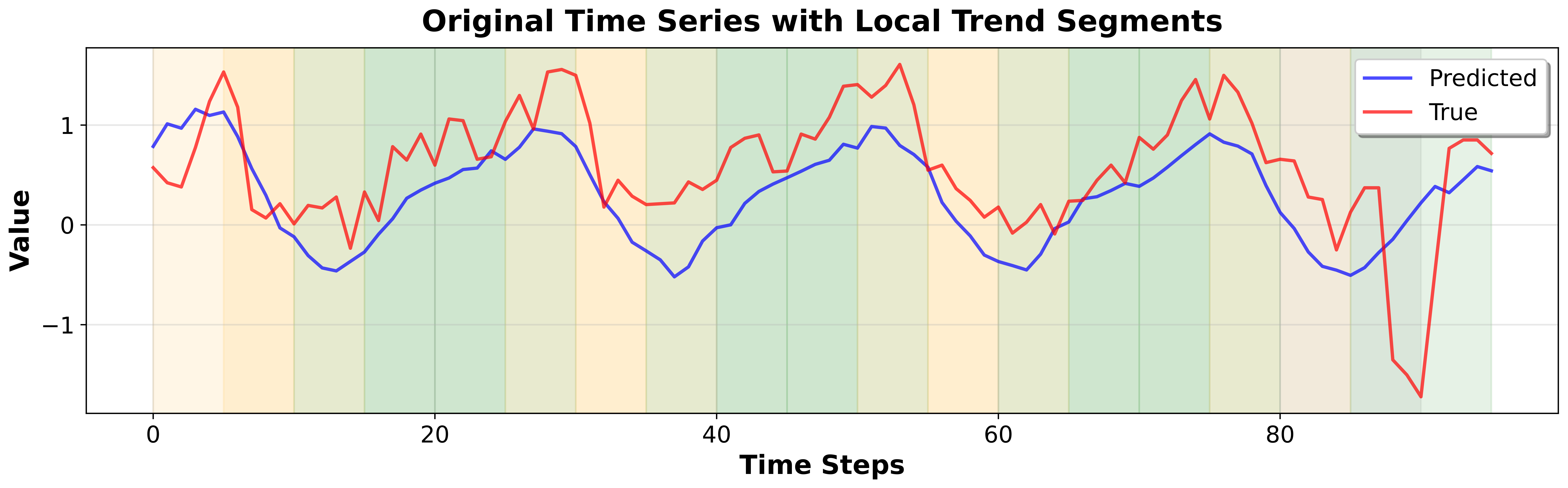}
\caption{Temporal-view reconstruction. The plot compares the predicted series with the ground truth over the input window}
\label{fig:temporal_reconstruction}
\end{figure}

\begin{figure}[htbp]
\centering
\includegraphics[width=0.9\linewidth]{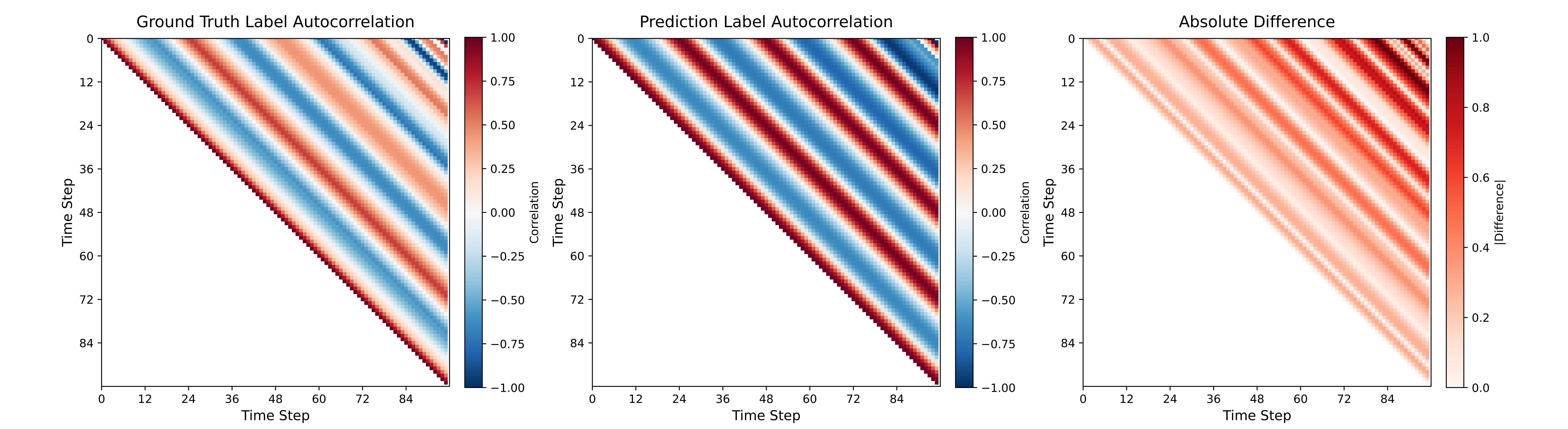}
\caption{Spectral-view reconstruction shown as autocorrelation matrices: ground truth (left), prediction (middle), and absolute difference (right). Off-diagonal bands mark recurring patterns}
\label{fig:spectral_autocorrelation}
\end{figure}

The reconstructions in Figs.~\ref{fig:temporal_reconstruction} and~\ref{fig:spectral_autocorrelation} show the two views in more detail. The temporal forecast follows the broad trajectory in this example. In the spectral view, the predicted autocorrelation matrix $A_{ij}=\mathrm{corr}(y_i,y_j)$ has recurring off-diagonal bands near those in the ground truth. The ablation below compares the branches' forecasting errors.

\subsection{Dual-Branch and Gate Ablation}

The former six-dataset, single-run ablation is replaced by the controlled three-seed comparison in Fig.~\ref{fig:synthetic_complementarity}. Its branch-wise results do not support complementary state-specific wins: the temporal branch is better in all three labeled states. Adaptive fusion is also worse than the validation-fitted fixed weight on average, and the gate correlation and shuffled-weight intervals include zero. These results qualify the motivation for dynamic fusion: the mechanism is present in HeteroMix, but its benefit is not established by this synthetic configuration.

\subsection{Loss Function Ablation Study}
Table~\ref{tab:ablation_loss} separates the effects of the two structural loss terms on Exchange-Rate and ETTh2. Periodic consistency lowers both MSE and MAE relative to the pointwise loss, while trend consistency alone changes the scores little. Using both terms gives the lowest reported MSE on each dataset. For ETTh2 MAE, the periodic term alone is marginally better (0.3671 versus 0.3680).

\begin{table}[t]
	\centering
	
	\caption{\textbf{Ablation of time--frequency structural consistency regularization.}
		We evaluate $\mathcal{L}_{\text{mse}}$ with optional periodic consistency $\mathcal{L}_{\text{per}}$ and trend consistency $\mathcal{L}_{\text{tr}}$.
		Lower is better.}
	\label{tab:ablation_loss}
	\begin{adjustbox}{width=0.76\linewidth}
\scriptsize
		\renewcommand{\arraystretch}{0.74}
		\setlength{\tabcolsep}{3pt}
		\begin{tabular}{lccccccc}
			\toprule
			\multirow{2}{*}{\textbf{Variant}} &
			\multicolumn{3}{c}{\textbf{Loss Terms}} &
			\multicolumn{2}{c}{\textbf{Exchange-Rate}} &
			\multicolumn{2}{c}{\textbf{ETTh2}} \\
			\cmidrule(lr){2-4} \cmidrule(lr){5-6} \cmidrule(lr){7-8}
			& $\mathcal{L}_{\text{mse}}$ & $\mathcal{L}_{\text{per}}$ & $\mathcal{L}_{\text{tr}}$
			& MSE & MAE & MSE & MAE \\
			\midrule
			MSE only
			& \checkmark & $\times$ & $\times$
			& 0.7722 & 0.6739 & 0.2711 & 0.3714 \\
			+ Periodic
			& \checkmark & \checkmark & $\times$
			& 0.6722 & 0.6446 & 0.2654 & \textbf{0.3671} \\
			+ Trend
			& \checkmark & $\times$ & \checkmark
			& 0.7717 & 0.6756 & 0.2701 & 0.3712 \\
			Full ($\mathcal{L}_{\text{mse}}+\mathcal{L}_{\text{per}}+\mathcal{L}_{\text{tr}}$)
			& \checkmark & \checkmark & \checkmark
			& \textbf{0.5899} & \textbf{0.6149} & \textbf{0.2628} & 0.3680 \\
			\bottomrule
		\end{tabular}
\end{adjustbox}
	
	\vspace{0.5mm}
	\begin{minipage}{0.76\linewidth}
		\scriptsize \raggedright \textit{Note.}
		Periodic and Trend denote $\mathcal{L}_{\text{per}}$ (periodic consistency)
		and $\mathcal{L}_{\text{tr}}$ (trend consistency), respectively.
		Bold indicates the best result.
	\end{minipage}
\end{table}

\subsection{History Window Length Ablation}
\label{sec:history_window_length}
\begin{figure}[htbp]
\centering
\begin{minipage}[t]{0.49\linewidth}
\centering
\includegraphics[width=\linewidth]{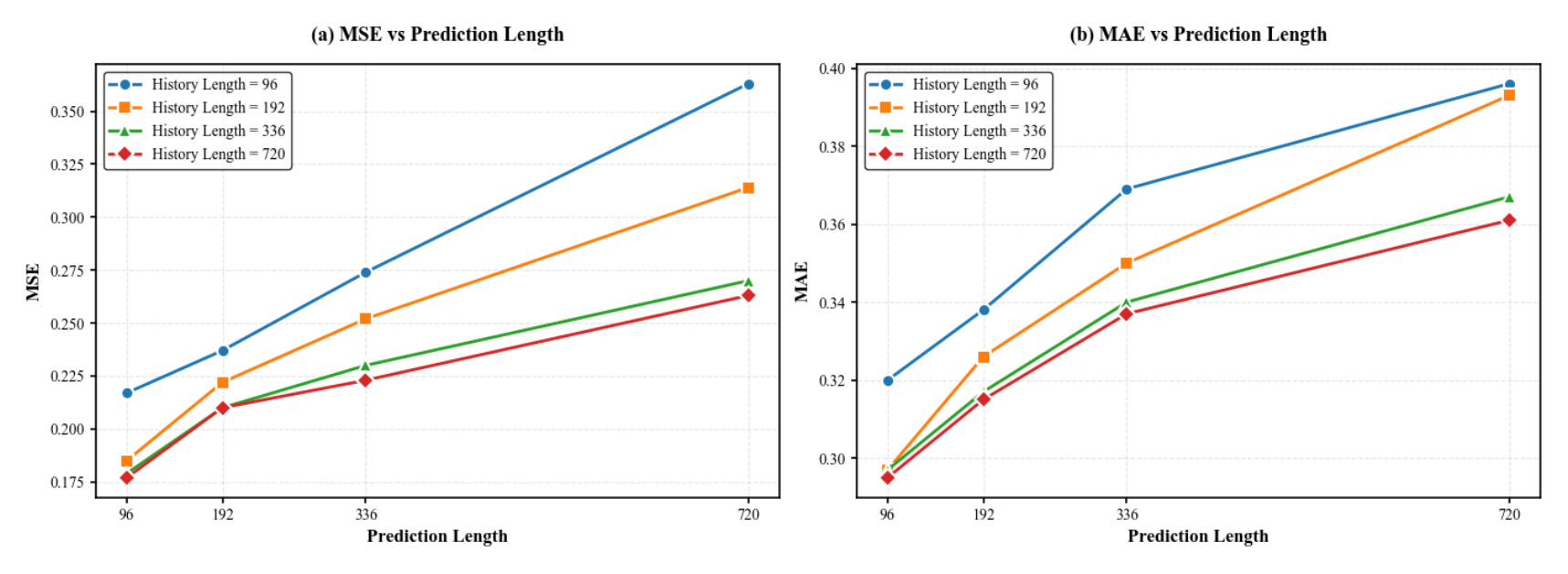}
\par\small (a) ETTh2
\end{minipage}\hfill
\begin{minipage}[t]{0.49\linewidth}
\centering
\includegraphics[width=\linewidth]{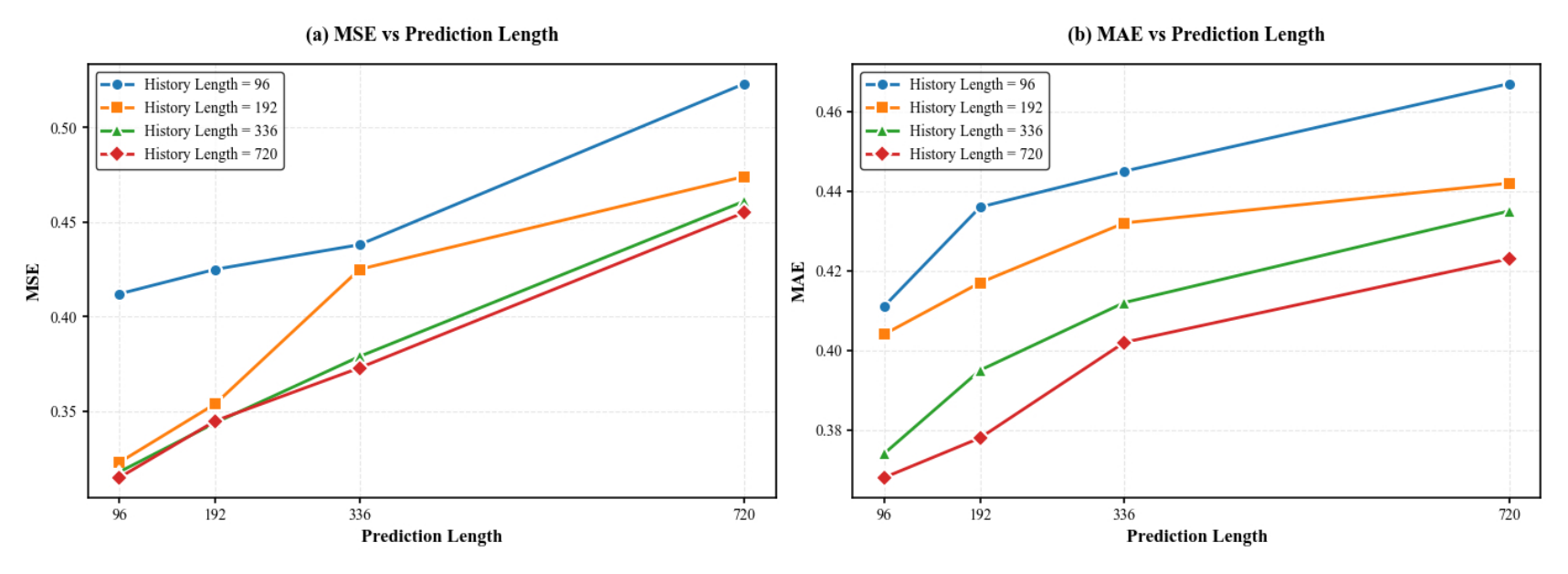}
\par\small (b) ETTm1
\end{minipage}
\caption{History-window ablation: (a) ETTh2 and (b) ETTm1. Within each dataset panel, the left plot reports mean squared error (MSE) and the right plot reports mean absolute error (MAE) across prediction lengths. Curve colors and markers identify the input history length $L\in\{96,192,336,720\}$, as shown in each legend; lower values indicate better accuracy}
\label{fig:history_window}
\end{figure}

We vary the input length $L \in \{96,192,336,720\}$ on ETTh2 and ETTm1 while keeping the model and training protocol fixed. Figure~\ref{fig:history_window} shows both datasets; longer windows generally have lower MSE and MAE, although the size of the difference depends on the dataset and forecast horizon.

\subsection{Efficiency Analysis}
\label{sec:efficiency_analysis}

\begin{figure}[htbp]
\centering
\begin{minipage}[t]{0.49\linewidth}
\centering
\includegraphics[width=\linewidth]{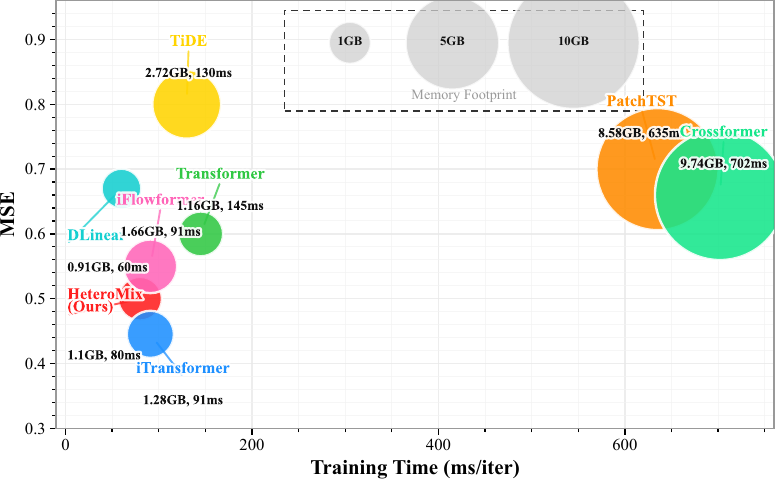}
\par\small (a) Traffic
\end{minipage}\hfill
\begin{minipage}[t]{0.49\linewidth}
\centering
\includegraphics[width=\linewidth]{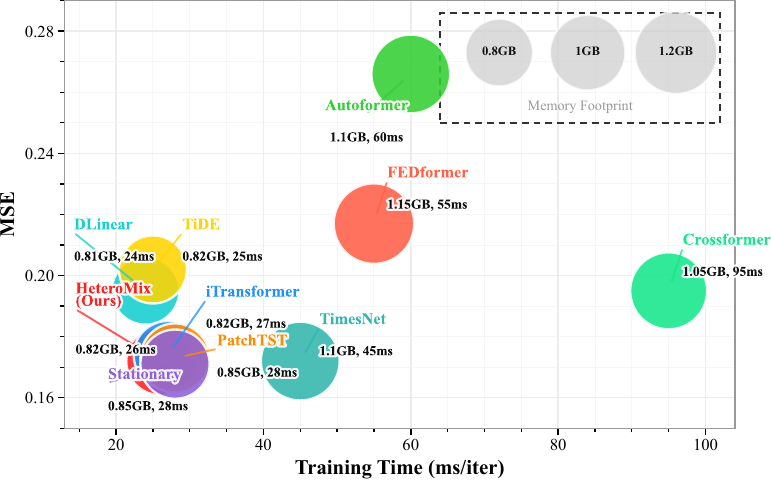}
\par\small (b) Weather
\end{minipage}
\caption{Efficiency: (a) Traffic and (b) Weather. In both panels, the x-axis shows training time per iteration, the y-axis shows mean squared error (MSE), and bubble area represents memory use. Points nearer the lower left have lower error and training time}
\label{fig:efficiency_analysis}
\end{figure}

Figure~\ref{fig:efficiency_analysis} places forecasting error alongside training time per iteration and memory use for Traffic and Weather. HeteroMix's position changes between the datasets, and it does not lead on all three measures. The trade-offs shown here apply to the tested hardware and settings.

\clearpage
\section{Conclusion}
HeteroMix combines separate temporal and spectral forecasts with a mixing weight that changes by channel and input window. It also uses a structural loss to account for cross-period changes and forecast-horizon shape. On four of the seven long-horizon datasets, it has the lowest reported average MSE and MAE; on PEMS, it has the lowest reported values for both metrics at horizon 96. The rankings are less consistent elsewhere. In the controlled synthetic experiment, the temporal branch has lower error in all three generated states, including periodic-dominant windows; adaptive fusion also does not outperform the validation-fitted fixed weight. The intended state-dependent complementarity and dynamic-fusion advantage are therefore not supported under this locked configuration. The reported synthetic intervals use three independent seeds; broader training and condition coverage remain open directions.

\appendix
\section{Experimental Setup}
\label{app:experimental_setup}
\subsection{Experimental Environment and Training Details}
\label{sec:app_env_training}

The long-horizon and traffic benchmark results in the main manuscript were implemented in Python 3.9 using PyTorch 1.13.1~\cite{pytorch1131} and run on NVIDIA Tesla V100 GPUs with CentOS 7.9 and CUDA 11.2. The replacement synthetic experiment used Python 3.9.21, PyTorch 2.3.1+cu121, NumPy 1.26.4, and CUDA 12.1 on an NVIDIA GeForce RTX 4070 Laptop GPU; the exact environment and package versions are saved with its reproducibility artifacts.

We trained all models using the Adam optimizer with a learning rate of $1\times10^{-3}$ and a batch size of 64.
Unless otherwise specified, models were trained for at most 10 epochs, with early stopping based on the validation loss using a patience of 3.
We applied dropout with a rate 0.1 to mitigate overfitting, and fixed the random seed to 2025 for reproducibility.
The regularization weights were fixed to $\lambda_{\mathrm{per}}=0.3$ and $\lambda_{\mathrm{tr}}=0.5$ for all datasets, without dataset-specific tuning.

\subsection{Baseline Methods}
We compare HeteroMix with recurrent, convolutional, linear, spectral, and Transformer-based forecasting methods.

\textbf{LSTM} uses recurrent layers to model temporal dependencies.  
\textbf{CNN} uses convolutions to capture local patterns.  
\textbf{DLinear} separates trend and residual components and forecasts them with linear projections \cite{dliner}.  
\textbf{FEDformer} combines frequency-domain decomposition with Fourier-based attention \cite{fedformer2022}.  
\textbf{TimesNet} models multi-scale periodic patterns \cite{TimesNet}.  
\textbf{FreTS} transforms the series to the frequency domain and models its spectrum \cite{frets2023}.  
\textbf{TFDNet} uses separate trend and seasonal blocks at multiple resolutions \cite{tfdnet}.  
\textbf{TimeKAN} applies Kolmogorov--Arnold Networks to multi-band frequency representations \cite{timekan}.  
\textbf{TimeMosaic} adapts patch granularity to local information density \cite{2026TimeMosaic}.  
\textbf{TimeFilter} uses a graph neural network to filter patch-specific spatiotemporal dependencies \cite{hu2025timefilter}.  
\textbf{TimeXer} combines patch-wise self-attention with variate-wise cross-attention for forecasting with exogenous variables \cite{2024timexer}.  
\textbf{PatchTST} tokenizes the series into patches and applies Transformer encoders \cite{patchtst2023}.  
\textbf{iTransformer} treats variables as tokens and models their dependencies with inverted self-attention \cite{itransformer}.  

We report MSE and MAE for all methods. We use official implementations when available; otherwise, we re-implement the method and tune its hyperparameters on the validation set.
	
\subsection{Controlled Synthetic Experiment: Generation and Evaluation}
\label{sec:synthetic_state_complementarity}

This controlled experiment replaces the earlier Short-term Abrupt Change (SAC), Regime Alternation (RA), and Multi-dimensional Fusion (MF) scenarios. For channel $c$, the generated sequence is
\begin{equation}
 x_c(t)=a_c(t)T_c(t)+b_c(t)P_c(t)+\epsilon_c(t),
\end{equation}
where $T_c$ is a smooth local trend with changing slope, $P_c$ is a sum of three sinusoids selected from periods $\{24,32,48,96\}$ with varying phase and slow amplitude modulation, and $\epsilon_c$ is Gaussian noise. The underlying trend and periodic components are standardized and decorrelated per channel; the composite signal is normalized to unit RMS before adding noise with standard deviation 0.18.

Each condition contains eight channels and 20,000 time steps. None has a fixed 1:1 trend-to-periodic coefficient ratio and remains mixed throughout. Weak and Strong use dominant-to-other coefficient ratios of 1.8:1 and 3:1, respectively. Their mean segment lengths are 1,200 and 420 steps; each state boundary uses a 64-step cosine transition. The three generated labels are trend-dominant, periodic-dominant, and mixed. Labels are assigned from the coefficient ratio using threshold 1.12. Channel state proportions differ as follows (columns are trend-dominant, periodic-dominant, and mixed; the same target proportions apply to Weak and Strong):

\begin{table}[t]
\centering
\caption{Target state proportions by channel for the switching conditions.}
\label{tab:synthetic_state_proportions}
\small
\begin{tabular}{lccc}
\toprule
Channel & Trend & Periodic & Mixed \\
\midrule
1 & 0.70 & 0.15 & 0.15 \\
2 & 0.15 & 0.70 & 0.15 \\
3 & 0.15 & 0.15 & 0.70 \\
4 & 0.55 & 0.25 & 0.20 \\
5 & 0.25 & 0.55 & 0.20 \\
6 & 0.20 & 0.35 & 0.45 \\
7 & 0.40 & 0.40 & 0.20 \\
8 & 0.35 & 0.20 & 0.45 \\
\bottomrule
\end{tabular}
\end{table}

For input and prediction lengths of 96, the chronological split uses $[0,14000)$ for training, $[14000,16000)$ for validation, and $[16000,20000)$ for testing. Windows are purged at split edges so an input-plus-target window cannot cross a boundary. Each split yields 13,809 training, 1,809 validation, and 3,809 test windows per condition and seed. Across the nine final condition/seed datasets, the observed per-channel signal variance ranges from 0.9932 to 1.0000 and the measured SNR ranges from 14.81 to 14.99 dB.

We use the original TemporalMixer, SpectralMixer, and PeriodicityNet implementation and leave the gate equation unchanged. The model uses $d_{model}=32$, 8 heads, 2 encoder layers, batch size 64, at most 10 epochs, patience 3, and learning rate $10^{-3}$. The existing branch auxiliary MSE weight is 0.1. The spectral configuration (cutoff ratio 0.25 and last-step readout) was selected using development validation only. A single global fixed weight is fitted on each run's validation forecasts. The shuffle control permutes gate weights across windows within each channel over 100 permutations.

Generator and model settings were locked after development seed 314159. Final evaluation uses independent seeds 2025, 2026, and 2027. The configuration checksum, full synthetic arrays and timestamp labels, validation/test predictions, branch errors, gate values, per-window metrics, confidence intervals, and plotting script are included in the accompanying reproducibility artifacts. The final results and their interpretation appear in the controlled synthetic figure and report in the main paper artifacts.
\subsection{Long-horizon Forecasting under Structural Heterogeneity}
\label{app:long_horizon}
Table~\ref{tab:results} reports scores at prediction lengths $\mathrm{PL}\in\{96,192,336,720\}$ on seven long-term multivariate benchmarks. Errors generally rise with the horizon, although the change varies by dataset and method.

\begin{table*}[t]
	\centering
	
	\scriptsize
	\setlength{\tabcolsep}{0.8pt}
	\caption{Long-term multivariate forecasting results with dataset averages (MSE/MAE, lower is better). Best results in \textbf{bold}, second best underlined.}
	\label{tab:results}
	\begin{adjustbox}{width=\linewidth,center}
	\begin{tabular}{llcccccccccccccccccccccc}
		\toprule
		\multirow{2}{*}{\textbf{Dataset}} & \multirow{2}{*}{\textbf{PL}} & 
		\multicolumn{2}{c}{\textbf{Ours}} & 
		\multicolumn{2}{c}{\textbf{TimeMosaic}} & 
		\multicolumn{2}{c}{\textbf{TimeFilter}} & 
		\multicolumn{2}{c}{\textbf{TimeXer}} & 
		\multicolumn{2}{c}{\textbf{TimeKAN}} & 
		\multicolumn{2}{c}{\textbf{DLinear}} & 
		\multicolumn{2}{c}{\textbf{iTransformer}} & 
		\multicolumn{2}{c}{\textbf{PatchTST}} & 
		\multicolumn{2}{c}{\textbf{FEDformer}} & 
		\multicolumn{2}{c}{\textbf{TimesNet}} & 
		\multicolumn{2}{c}{\textbf{TFDNet}} \\
		& & MSE & MAE & MSE & MAE & MSE & MAE & MSE & MAE & MSE & MAE & MSE & MAE & MSE & MAE & MSE & MAE & MSE & MAE & MSE & MAE & MSE & MAE \\
		\midrule
		
		\multirow{5}{*}{exchange\_rate} 
		& 96 & \underline{0.085} & 0.215 & \textbf{0.082} & \textbf{0.200} & 0.086 & \underline{0.206} & 0.087 & \underline{0.206} & 0.120 & 0.249 & 0.122 & 0.265 & 0.086 & \underline{0.206} & 0.091 & 0.209 & 0.202 & 0.322 & 0.107 & 0.234 & 0.146 & 0.275 \\
		& 192 & \textbf{0.167} & \underline{0.302} & \underline{0.169} & \textbf{0.294} & 0.228 & 0.340 & 0.192 & 0.311 & 0.219 & 0.338 & 0.206 & 0.349 & 0.180 & 0.303 & 0.180 & \underline{0.302} & 0.280 & 0.392 & 0.226 & 0.344 & 0.242 & 0.358 \\
		& 336 & \textbf{0.256} & \textbf{0.375} & 0.328 & \underline{0.414} & 0.336 & 0.420 & 0.365 & 0.438 & 0.375 & 0.448 & \underline{0.297} & 0.419 & 0.337 & 0.420 & 0.345 & 0.427 & 0.412 & 0.479 & 0.367 & 0.448 & 0.384 & 0.457 \\
		& 720 & \textbf{0.581} & \textbf{0.614} & 0.812 & 0.680 & 1.562 & 0.958 & 0.973 & 0.739 & 0.930 & 0.735 & \underline{0.631} & \underline{0.633} & 0.859 & 0.700 & 0.877 & 0.708 & 1.121 & 0.818 & 0.964 & 0.746 & 0.951 & 0.745 \\
		\cmidrule{2-24}
		& Avg & \textbf{0.272} & \textbf{0.377} & 0.348 & \underline{0.397} & 0.553 & 0.481 & 0.404 & 0.424 & 0.411 & 0.443 & \underline{0.314} & 0.417 & 0.366 & 0.407 & 0.373 & 0.412 & 0.504 & 0.503 & 0.416 & 0.443 & 0.431 & 0.459 \\
		\midrule
		\multirow{5}{*}{ETTm2} 
		& 96 & \textbf{0.115} & \textbf{0.228} & 0.121 & 0.236 & 0.137 & 0.250 & 0.135 & 0.255 & 0.125 & 0.240 & 0.126 & 0.245 & 0.122 & 0.235 & \underline{0.117} & \underline{0.231} & 0.123 & 0.246 & 0.123 & 0.238 & 0.145 & 0.264 \\
		& 192 & \textbf{0.146} & \textbf{0.259} & \underline{0.148} & \underline{0.260} & 0.165 & 0.285 & 0.160 & 0.275 & 0.149 & 0.263 & 0.153 & 0.271 & 0.156 & 0.268 & 0.149 & 0.262 & 0.161 & 0.283 & 0.152 & 0.265 & 0.172 & 0.287 \\
		& 336 & \textbf{0.176} & \textbf{0.284} & \underline{0.182} & \underline{0.287} & 0.195 & 0.308 & 0.190 & 0.298 & 0.185 & 0.296 & 0.187 & 0.301 & 0.193 & 0.300 & 0.186 & 0.293 & 0.201 & 0.313 & 0.187 & 0.291 & 0.205 & 0.321 \\
		& 720 & \textbf{0.224} & \textbf{0.322} & \underline{0.238} & \underline{0.326} & 0.276 & 0.359 & 0.257 & 0.347 & 0.245 & 0.342 & 0.241 & 0.345 & 0.246 & 0.338 & 0.244 & 0.337 & 0.267 & 0.359 & 0.241 & 0.341 & 0.265 & 0.353 \\
		\cmidrule{2-24}
		& Avg & \textbf{0.165} & \textbf{0.273} & \underline{0.172} & \underline{0.277} & 0.193 & 0.301 & 0.186 & 0.294 & 0.176 & 0.285 & 0.177 & 0.291 & 0.179 & 0.285 & 0.174 & 0.281 & 0.188 & 0.300 & 0.176 & 0.284 & 0.197 & 0.306 \\
		\midrule
		
		\multirow{5}{*}{weather} 
		& 96 & 0.173 & 0.212 & 0.165 & \textbf{0.200} & \textbf{0.159} & 0.213 & 0.163 & 0.215 & \underline{0.162}& \underline{0.210} & 0.198 & 0.259 & 0.176 & 0.215 & 0.174 & 0.215 & 0.405 & 0.451 & 0.199 & 0.253 & 0.224 & 0.267 \\
		& 192 & 0.215 & 0.253 & 0.215 & \textbf{0.243} & \textbf{0.202} & \underline{0.246} & 0.214 & 0.247 & \underline{0.212} & 0.253 & 0.238 & 0.296 & 0.225 & 0.257 & 0.225 & 0.259 & 0.638 & 0.593 & 0.243 & 0.283 & 0.287 & 0.300 \\
		& 336 & \textbf{0.261} & \textbf{0.279} & 0.272 & \underline{0.286} & 0.272 & 0.299 & \textbf{0.261} & 0.290 & \underline{0.266} & 0.298 & 0.283 & 0.333 & 0.281 & 0.298 & 0.275 & 0.297 & 0.795 & 0.670 & 0.277 & 0.308 & 0.338 & 0.334 \\
		& 720 & \textbf{0.328} & 0.343 & 0.353 & \textbf{0.340} & 0.342 & \underline{0.341} & \underline{0.340} & \underline{0.341} & 0.345 & 0.348 & 0.346 & 0.382 & 0.359 & 0.351 & 0.352 & 0.346 & 1.095 & 0.783 & 0.350 & 0.362 & 0.390 & 0.368 \\
		\cmidrule{2-24}
		& Avg & \textbf{0.244} & \underline{0.272} & 0.251 & \textbf{0.267} & \textbf{0.244} & 0.275 & \underline{0.245} & 0.273 & 0.246 & 0.277 & 0.266 & 0.318 & 0.260 & 0.280 & 0.257 & 0.279 & 0.733 & 0.624 & 0.267 & 0.302 & 0.310 & 0.317 \\
		\midrule
		
		\multirow{5}{*}{ETTh2} 
		& 96 & 0.183 & 0.293 & \textbf{0.176} & \textbf{0.279} & 0.187 & 0.294 & \underline{0.180} & \underline{0.289} & 0.192 & 0.298 & 0.203 & 0.316 & 0.187 & 0.294 & 0.181 & \underline{0.289} & 0.232 & 0.345 & 0.205 & 0.313 & 0.296 & 0.385 \\
		& 192 & \underline{0.217} & \underline{0.320} & 0.237 & 0.334 & 0.248 & 0.343 & 0.245 & 0.340 & \textbf{0.191} & \textbf{0.298} & 0.240 & 0.347 & 0.230 & 0.329 & 0.222 & 0.322 & 0.262 & 0.363 & 0.267 & 0.357 & 0.336 & 0.410 \\
		& 336 & \textbf{0.237} & \textbf{0.338} & 0.262 & 0.352 & 0.314 & 0.402 & 0.310 & 0.398 & 0.261 & 0.355 & 0.264 & 0.368 & 0.263 & 0.354 & \underline{0.255} & \underline{0.350} & 0.308 & 0.399 & 0.279 & 0.368 & 0.363 & 0.427 \\
		& 720 & \textbf{0.262} & \textbf{0.367} & 0.327 & 0.396 & 0.433 & 0.473 & 0.345 & 0.410 & \underline{0.285} & \underline{0.371} & 0.311 & 0.412 & 0.317 & 0.392 & 0.325 & 0.397 & 0.325 & 0.412 & 0.363 & 0.425 & 0.425 & 0.462 \\
		\cmidrule{2-24}
		& Avg & \textbf{0.225} & \textbf{0.330} & 0.251 & 0.340 & 0.296 & 0.378 & 0.270 & 0.359 & \underline{0.232} & \underline{0.331} & 0.255 & 0.361 & 0.249 & 0.342 & 0.246 & 0.340 & 0.282 & 0.380 & 0.279 & 0.366 & 0.355 & 0.421 \\
		\midrule
		
		\multirow{5}{*}{ETTm1} 
		& 96 & \textbf{0.363} & \textbf{0.396} & 0.449 & 0.458 & 0.548 & 0.472 & 0.485 & 0.482 & 0.400 & 0.427 & 0.381 & 0.410 & 0.377 & 0.407 & \underline{0.374} & \underline{0.399} & 0.442 & 0.475 & 0.382 & 0.427 & 0.471 & 0.470 \\
		& 192 & \textbf{0.423} & \textbf{0.425} & 0.485 & 0.498 & 0.509 & 0.480 & 0.515 & 0.500 & 0.464 & 0.460 & 0.441 & 0.439 & 0.437 & 0.439 & 0.433 & \underline{0.437} & 0.503 & 0.508 & \underline{0.425} & 0.442 & 0.538 & 0.500 \\
		& 336 &\underline{ 0.485} & \textbf{0.458} & 0.590 & 0.528 & 0.597 & 0.522 & 0.580 & 0.530 & 0.532 & 0.497 & 0.501 & \underline{0.472} & 0.508 & 0.480 & 0.497 & 0.476 & 0.554 & 0.539 & \textbf{0.473} & 0.485 & 0.608 & 0.534 \\
		& 720 & \textbf{0.511} & \textbf{0.496} & 0.654 & 0.566 & 0.659 & 0.562 & 0.693 & 0.596 & 0.603 & 0.543 & 0.559 & \underline{0.514} & 0.582 & 0.526 & \underline{0.550} & 0.515 & 0.658 & 0.591 & 0.551 & 0.533 & 0.678 & 0.575 \\
		\cmidrule{2-24}
		& Avg & \textbf{0.446} & \textbf{0.444} & 0.545 & 0.513 & 0.578 & 0.509 & 0.568 & 0.527 & 0.500 & 0.482 & 0.471 & 0.459 & 0.476 & 0.463 & 0.464 & \underline{0.457} & 0.539 & 0.528 & \underline{0.458} & 0.472 & 0.574 & 0.520 \\
		\midrule
		
		\multirow{5}{*}{solar\_AL}
		& 96 & \underline{0.200} & \underline{0.231} & 0.209 & 0.248 & \textbf{0.193} & \textbf{0.223} & 0.238 & 0.308 & - & - & 0.290 & 0.378 & 0.203 & 0.237 & 0.265 & 0.323 & 0.286 & 0.341 & 0.373 & 0.358 & 0.397 & 0.408 \\
		& 192 & \textbf{0.225} & \underline{0.254} & 0.238 & 0.272 & \underline{0.226} & \textbf{0.249} & 0.265 & 0.330 & - & - & 0.320 & 0.398 & 0.233 & 0.261 & 0.288 & 0.332 & 0.291 & 0.337 & 0.397 & 0.376 & 0.429 & 0.421 \\
		& 336 & \textbf{0.235} & \underline{0.269} & 0.255 & 0.277 & \textbf{0.235} & \textbf{0.261} & 0.280 & 0.345 & - & - & 0.353 & 0.415 & \underline{0.248} & 0.273 & 0.301 & 0.339 & 0.354 & 0.416 & 0.420 & 0.380 & 0.461 & 0.432 \\
		& 720 & \textbf{0.239} & \textbf{0.268} & 0.257 & 0.284 & \textbf{0.239} & \textbf{0.268} & 0.297 & 0.352 & - & - & 0.347 & 0.403 & \underline{0.243} & \underline{0.272} & 0.285 & 0.336 & 0.380 & 0.437 & 0.420 & 0.381 & 0.454 & 0.422 \\
		\cmidrule{2-24}
		& Avg & \underline{0.225} & \underline{0.256} & 0.240 & 0.270 & \textbf{0.223} & \textbf{0.250} & 0.270 & 0.334 & - & - & 0.328 & 0.399 & 0.232 & 0.261 & 0.285 & 0.333 & 0.328 & 0.383 & 0.403 & 0.374 & 0.435 & 0.421 \\
		\midrule
		
		\multirow{5}{*}{ETTh1} 
		& 96 & 0.465 & 0.493 & 0.552 & 0.524 & 0.440 & 0.455 & 0.561 & 0.523 & 0.781 & 0.626 & 0.547 & 0.518 &\underline{0.434 }& \underline{0.450} & 0.436 & \textbf{0.449} & 0.551 & 0.544 & \textbf{0.421} & 0.452 & 0.990 & 0.708 \\
		& 192 & 0.496 & 0.491 & 0.628 & 0.567 & 0.510 & 0.503 & 0.630 & 0.590 & 0.927 & 0.694 & 0.598 & 0.551 & 0.496 & 0.496 & \underline{0.493} & \textbf{0.488} & 0.616 & 0.581 & \textbf{0.482} & \underline{0.489} & 1.053 & 0.736 \\
		& 336 & \underline{0.534} & \textbf{0.518} & 0.655 & 0.584 & 0.617 & 0.571 & 0.700 & 0.625 & 0.922 & 0.694 & 0.643 & 0.579 & 0.557 & 0.533 & 0.553 & 0.527 & 0.753 & 0.644 & \textbf{0.526} & \underline{0.522} & 1.114 & 0.762 \\
		& 720 & \textbf{0.654} & \textbf{0.595} & 0.807 & 0.668 & 0.912 & 0.767 & 0.852 & 0.686 & 1.084 & 0.773 & 0.777 & 0.651 & \underline{0.684} & \underline{0.620} & 0.719 & \underline{0.620} & 0.830 & 0.701 & 0.717 & 0.636 & 1.258 & 0.830 \\
		\cmidrule{2-24}
		& Avg & \textbf{0.537} & \underline{0.524} & 0.661 & 0.586 & 0.620 & 0.574 & 0.686 & 0.606 & 0.929 & 0.697 & 0.641 & 0.575 & \underline{0.543} & 0.525 & 0.550 & \textbf{0.521} & 0.688 & 0.618 & \textbf{0.537} & 0.525 & 1.104 & 0.759 \\
	\bottomrule
	\end{tabular}
	\end{adjustbox}
	
	\vspace{0.2cm}
	{\footnotesize\raggedright\textit{Note:} PL denotes prediction length. Bold denotes the best result, including ties; underline denotes the second distinct result, including ties; ``-'' indicates unavailable results. Lower MSE/MAE values indicate better forecasting performance.\par}
\end{table*}
\vspace{-0.6em}
HeteroMix has the lowest average MSE and MAE on Exchange-Rate, ETTh2, ETTm1, and ETTm2, and leads at every horizon on ETTm2. The picture is less uniform elsewhere: PatchTST has lower average MAE on ETTh1, HeteroMix ties for the lowest average MSE on Weather, and it ranks second on both measures on Solar-AL. These rankings do not hold at every horizon. Because the table reports point estimates without across-seed uncertainty or significance tests, small differences warrant caution.

\section{Algorithm and Methodology Details}
\subsection{HeteroMix Framework}
The algorithm below shows how the temporal and spectral forecasts are combined using the PeriodicityNet scores.
	
\begin{algorithm}[t]
	\caption{Frequency-Temporal Fusion Forecasting}
	\label{alg:main}
	\small
	\begin{flushleft}
		\textbf{Input:} Time series $\mathbf{X} \in \mathbb{R}^{B \times L \times C}$, prediction length $T_{\text{pred}}$ \\
		\textbf{Output:} Forecast $\mathbf{Y} \in \mathbb{R}^{B \times T_{\text{pred}} \times C}$
	\end{flushleft}
	\begin{algorithmic}[1]
		\State \textit{// Frequency Branch: extract spectral patterns}
		\State $\mathbf{X}_{\text{emb}} \leftarrow \text{Conv1D}(\mathbf{X})$ \hfill $\triangleright$ Temporal convolution embedding
		\State $\mathbf{X}_{\text{freq}} \leftarrow \text{FFT}(\mathbf{X}_{\text{emb}})$ \hfill $\triangleright$ Transform to frequency domain
		\State $\mathbf{X}_{\text{freq}} \leftarrow \text{LowPassFilter}(\mathbf{X}_{\text{freq}})$ \hfill $\triangleright$ Remove high-frequency noise
		\State $\mathbf{X}_{\text{freq}} \leftarrow \text{ComplexMLP}(\mathbf{X}_{\text{freq}})$ \hfill $\triangleright$ Process with ModReLU activation
		\State $\hat{\mathbf{Y}}_F \leftarrow \text{FullyConnected}(\text{IFFT}(\mathbf{X}_{\text{freq}}))$ \hfill $\triangleright$ Generate frequency-based prediction
		\State 
		\State \textit{// Temporal Branch: multi-scale patch modeling}
		\State $\mathbf{X}_{\text{norm}} \leftarrow \text{RevIN}(\mathbf{X}, \text{mode}=\text{norm})$ \hfill $\triangleright$ Reversible normalization
		\For{$s = 1, 2$}
		\State $\mathbf{P}_s \leftarrow \text{ExtractPatches}(\mathbf{X}_{\text{norm}}, \text{scale}_s)$ \hfill $\triangleright$ Extract patches at scale $s$
		\State $\hat{\mathbf{Y}}_s \leftarrow \text{MLP}_s(\mathbf{P}_s)$ \hfill $\triangleright$ Scale-specific prediction
		\EndFor
		\State $\hat{\mathbf{Y}}_T \leftarrow \text{FusionMLP}(\text{Concat}(\hat{\mathbf{Y}}_1, \hat{\mathbf{Y}}_2))$ \hfill $\triangleright$ Fuse multi-scale predictions
		\State $\hat{\mathbf{Y}}_T \leftarrow \text{RevIN}(\hat{\mathbf{Y}}_T, \text{mode}=\text{denorm})$ \hfill $\triangleright$ Denormalization
		\State 
		\State \textit{// Adaptive fusion based on periodicity strength}
		\State $\boldsymbol{\pi} \leftarrow \text{PeriodicityNet}(\mathbf{X})$ \hfill $\triangleright$ Compute channel-wise periodicity scores
		\State $\mathbf{Y} \leftarrow \boldsymbol{\pi} \odot \hat{\mathbf{Y}}_F + (1-\boldsymbol{\pi}) \odot \hat{\mathbf{Y}}_T$ \hfill $\triangleright$ Weighted combination
		\Return $\mathbf{Y}$
	\end{algorithmic}
\end{algorithm}
	
\subsection{PeriodicityNet for Channel-wise Periodicity Scoring}
PeriodicityNet estimates a periodicity score for each channel and uses it to weight the spectral forecast.

\begin{algorithm}[t]
	\caption{PeriodicityNet for Channel-wise Scoring}
	\label{alg:periodicity}
	\small
	\begin{flushleft}
		\textbf{Input:} Time series $\mathbf{X} \in \mathbb{R}^{B \times L \times C}$ \\
		\textbf{Output:} Periodicity scores $\boldsymbol{\pi} \in [0,1]^{B \times C}$
	\end{flushleft}
	\begin{algorithmic}[1]
		\State $\mathbf{X}_{\text{flat}} \leftarrow \text{Reshape}(\mathbf{X}, B \cdot C \times L)$ \hfill $\triangleright$ Flatten for parallel processing
		\State $\mathbf{X}_{\text{fft}} \leftarrow \text{FFT}(\mathbf{X}_{\text{flat}})$ \hfill $\triangleright$ Compute frequency representation
		\State 
		\State \textit{// Extract three complementary periodicity features}
		\State $f_1 \leftarrow \text{AutocorrelationPeak}(\mathbf{X}_{\text{fft}})$ \hfill $\triangleright$ Measures temporal self-similarity
		\State $f_2 \leftarrow \text{PowerConcentration}(\mathbf{X}_{\text{fft}})$ \hfill $\triangleright$ Dominant frequency strength
		\State $f_3 \leftarrow \text{SpectralEntropy}(\mathbf{X}_{\text{fft}})$ \hfill $\triangleright$ Frequency distribution uniformity
		\State 
		\State \textit{// Neural network scoring module}
		\State $\mathbf{F} \leftarrow \text{Stack}(f_1, f_2, f_3)$ \hfill $\triangleright$ Combine features into $[B \cdot C, 3]$
		\State $\boldsymbol{\pi}_{\text{flat}} \leftarrow \sigma\left(\text{MLP}(\text{LayerNorm}(\mathbf{F}))\right)$ \hfill $\triangleright$ Map to $[0,1]$ via sigmoid
		\State $\boldsymbol{\pi} \leftarrow \text{Reshape}(\boldsymbol{\pi}_{\text{flat}}, B \times C)$ \hfill $\triangleright$ Restore channel dimension
		\Return $\boldsymbol{\pi}$
	\end{algorithmic}
\end{algorithm}

\section*{Declarations}

\subsection*{Data availability}
The real-world datasets analyzed in this study are publicly available. The ETT benchmarks, including ETTh1, ETTh2, ETTm1, and ETTm2, are available from the ETTDataset repository~\citep{dataset_ettdataset}. Weather, Exchange-Rate, and Solar-AL are available from the preprocessed long-term forecasting benchmark collection released alongside Autoformer~\citep{dataset_autoformer}. The PEMS datasets, including PEMS03, PEMS04, PEMS07, and PEMS08, are available from the STSGCN data release~\citep{dataset_stsgcn}. The synthetic sequences used in the controlled heterogeneity experiments were generated according to the procedures described in Appendix~\ref{sec:synthetic_state_complementarity}. No restricted or private data were used in this study.

\subsection*{Author contributions}
Furong Peng: Conceptualization, Writing -- original draft, Supervision, Funding acquisition. Zhaotong Meng: Methodology, Software, Validation, Investigation, Data curation, Writing -- original draft, Visualization. Enshuang Wang: Writing -- review and editing, Visualization. Xuan Lu: Writing -- review and editing, Supervision.

\bibliographystyle{plainnat}
\bibliography{ref}
\end{document}